\documentclass{article}

\usepackage[final,sglblindworkshop]{neurips_2026}

\usepackage[utf8]{inputenc}
\usepackage[T1]{fontenc}
\usepackage{amsfonts}
\usepackage{amsmath}
\usepackage{amssymb}
\usepackage{array}
\usepackage{booktabs}
\usepackage{float}
\usepackage{graphicx}
\usepackage{pdflscape}
\usepackage{hyperref}
\usepackage{microtype}
\usepackage{nicefrac}
\usepackage{tabularx}
\usepackage{url}
\usepackage{xcolor}
\usepackage{colortbl}
\usepackage{wrapfig}
\usepackage{tcolorbox}
\tcbuselibrary{skins,breakable}
\usepackage{etoolbox}
\usepackage{needspace}

\definecolor{humanAccent}{HTML}{4A60B3}
\definecolor{agentAccent}{HTML}{9467BD}
\definecolor{subagentAccent}{HTML}{6F568A}
\definecolor{dialogueBackground}{HTML}{F8F9FB}
\definecolor{dialogueBorder}{HTML}{B7BECA}
\definecolor{titleFill}{HTML}{E7EBF4}
\definecolor{titleText}{HTML}{2F3640}
\colorlet{humanBubble}{humanAccent!13!white}
\colorlet{agentBubble}{agentAccent!14!white}
\colorlet{subagentBubble}{subagentAccent!21!white}
\colorlet{humanLabel}{humanAccent!86!black}
\colorlet{agentLabel}{agentAccent!69!black}
\colorlet{subagentLabel}{subagentAccent!78!black}

\newtcolorbox{episode}[2][]{%
  enhanced,
  title={#2},
  fonttitle=\small\bfseries,coltitle=titleText,
  attach boxed title to top left={xshift=6pt,yshift=-\tcboxedtitleheight/2},
  boxed title style={%
    colback=titleFill,colframe=dialogueBorder,
    boxrule=.5pt,arc=5pt,boxsep=0pt,
    left=6pt,right=6pt,top=2pt,bottom=2pt,
  },
  colback=dialogueBackground,colframe=dialogueBorder,
  boxrule=.45pt,arc=7pt,boxsep=0pt,
  left=6pt,right=6pt,top=10pt,bottom=5pt,
  before skip=4pt,after skip=3pt,
  before upper={\setlength{\parindent}{0pt}\setlength{\parskip}{0pt}},
  #1,
}
\newtcolorbox{dialoguebubble}[1][]{%
  width=\linewidth,before skip=0pt,after skip=0pt,
  boxrule=0pt,arc=5pt,boxsep=0pt,
  left=6pt,right=6pt,top=2pt,bottom=2pt,
  fontupper=\small,
  before upper={\raggedright\setlength{\parindent}{0pt}\setlength{\parskip}{0pt}},
  #1,
}
\newtcbox{\speakerbadge}{%
  on line,
  colback=bubbleFill!48!white,colframe=bubbleLabel!52!white,
  colupper=bubbleLabel,
  fontupper=\footnotesize\bfseries,
  boxrule=.42pt,arc=3pt,boxsep=0pt,
  left=3.5pt,right=3.5pt,top=.7pt,bottom=.7pt,
}
\newlength{\transcriptbubblegap}
\newcommand{\TranscriptQuote}[2]{%
  \par\noindent\begingroup
  \ifstrequal{#1}{Human}{%
    \colorlet{bubbleFill}{humanBubble}%
    \colorlet{bubbleLabel}{humanLabel}%
  }{%
    \ifstrequal{#1}{Subagent Report}{%
      \colorlet{bubbleFill}{subagentBubble}%
      \colorlet{bubbleLabel}{subagentLabel}%
    }{%
      \colorlet{bubbleFill}{agentBubble}%
      \colorlet{bubbleLabel}{agentLabel}%
    }%
    \null\hfill
  }%
  \begin{minipage}{.96\linewidth}
    \begin{dialoguebubble}[colback=bubbleFill]
      \speakerbadge{#1}%
      \enspace\textquotedblleft#2\textquotedblright
    \end{dialoguebubble}
  \end{minipage}%
  \endgroup\par\vspace{\transcriptbubblegap}%
}
\newcommand{\omitted}{[\ldots]}
\newenvironment{transcriptentry}{%
  \par\addvspace{8pt}\noindent\begin{minipage}{\linewidth}%
}{\end{minipage}\par}
\newcommand{\TranscriptSummary}[1]{%
  \noindent{\small\textbf{Summary}\enspace #1\par}}
\newcommand{\Editorial}[1]{\textit{[#1]}}
\newcommand{\TranscriptEvidence}[1]{%
  \par\noindent\begin{dialoguebubble}[colback=dialogueBackground]
    \textbf{Tool result (condensed)}\enspace #1
  \end{dialoguebubble}\par\vspace{\transcriptbubblegap}}

\title{Accelerating QSAR Modeling with Human-AI Collaboration: A Case Study from a Computational Blind Challenge}
\workshoptitle{ML4Molecules}

\author{%
  \normalfont\textbf{Thibaud Southiratn}\textsuperscript{1,2,*}\quad
  \textbf{Philippe Schwaller}\textsuperscript{2,3}\quad
  \textbf{Samuel Genheden}\textsuperscript{1,*} \\
  \normalfont\small\textsuperscript{1}Molecular AI, Discovery Sciences, R\&D, AstraZeneca, Gothenburg, Sweden \\
  \normalfont\small\textsuperscript{2}Laboratory of Artificial Chemical Intelligence (LIAC), \\
  \normalfont\small\'{E}cole Polytechnique F\'{e}d\'{e}rale de Lausanne (EPFL), Lausanne, Switzerland \\
  \normalfont\small\textsuperscript{3}National Centre of Competence in Research (NCCR) Catalysis, Lausanne, Switzerland \\
  \normalfont\small\textsuperscript{*}Corresponding author(s): \\
  \normalfont\small\texttt{\{thibaud.southiratn,samuel.genheden\}@astrazeneca.com} \\
}

\begin{document}

\maketitle

\begin{abstract}

Large language models (LLMs) enable agents that can accelerate research in formally verifiable domains, but their utility in empirical or noisy settings such as drug discovery remains less well characterized.
We examine this question through our participation in the activity track of the OpenADMET Pregnane X Receptor (PXR) Blind Challenge, which required predicting PXR induction potency (\(pEC_{50}\)) from given molecular structures.
Over an approximately 12-day campaign, our approach coupled an LLM-powered agent with human strategic guidance. 
Our submission ranked 13th among 100 evaluated entries and was placed in Tier~1, the highest-performing statistical group, with a reported MAE of \(0.4221 \pm 0.0285\) on the 260-compound AS2 set, whose structures were visible but labels remained hidden through submission.
In this work, we study the discovery process by illustrating our modeling strategy, highlighting our lessons learned during the challenge and providing post-competition analysis of human-agent interactions.
The human authors framed the problem, seeded and prioritized modeling hypotheses, revised evaluation policies, and authorized the final submission, while the agent implemented, orchestrated, and debugged experiments.
This case study demonstrates the potential of mixed-initiative human--agent workflows to produce competitive solutions in scientific machine learning while retaining human oversight.
\end{abstract}

\section{Introduction}
\label{sec:introduction}

Scientific machine learning increasingly requires navigating design spaces spanning data curation and partitioning, molecular representations, model architectures, optimization, validation, and ensembling.
Because these choices interact, systematic exploration is costly and necessarily selective.
LLM-based agents can now participate across much of this loop by proposing alternatives, modifying and executing code, analyzing outputs, and iterating in response to evidence.
Broader multi-agent frameworks have been developed to support scientific research, including hypothesis generation and biomedical workflows~\citep{gottweis2026coscientist,ghareeb2026robin,huang2026biomni}, while the present case study focuses exclusively on steering a general-purpose coding agent to assist a researcher in iterative optimization of closed-loop QSAR (quantitative structure--activity relationship) modeling.
We therefore study a human-steered use of a general-purpose coding agent rather than presenting the resulting system as a fully autonomous scientist.

In drug discovery, QSAR models help prioritize compounds throughout iterative design--make--test--analyze (DMTA) cycles by prospectively estimating potency and absorption, distribution, metabolism, excretion and toxicity (ADMET) properties~\citep{mervin2024qsartuna}.
Retrospective benchmarks remain essential for method development, but repeated access to their labels and established modeling practices can make practical generalization difficult to assess.
Community-wide blind prediction challenges---including CASP for protein structure prediction~\citep{kryshtafovych2023casp15} and CACHE, SAMPL, and D3R for molecular discovery~\citep{li2024cache1,isik2021sampl6,parks2020d3r}---complement such benchmarks by evaluating methods against shared experimental outcomes withheld during development~\citep{chodera2026blind}.
Beyond independent evaluation, blind competitions encourage prospective methodological creativity and enable retrospective analysis of how modeling choices perform under shared experimental constraints~\citep{fischer2025deep,openadmet2026retrospective,castellanos2026assessing}.
In staged settings, however, intermediate feedback, repeated internal validation, and visible test structures can still shape the resulting models.

The OpenADMET PXR Induction Blind Challenge provided another opportunity to study these settings.
Pregnane X receptor (PXR) is a xenobiotic-sensing nuclear receptor whose activation can induce CYP-mediated drug metabolism and cause drug-drug interactions~\citep{ramanjulu2021pxr,fraser2026avoidome}.
The activity track required predicting PXR induction potency (\(pEC_{50}\)) from molecular structures, given as SMILES strings.
We did not participate in the challenge’s first phase; our challenge participation spanned approximately 12 days near the submission deadline and culminated in a heterogeneous ensemble of five models whose predictions were frozen before final held-out test labels were released.
The organizers reported participation from over 350 individuals and evaluated 100 final entries in the activity prediction track. Our submission ranked 13th and was placed in Tier~1, the highest-performing statistical tier.

Rather than introducing a new model architecture, we treat the development campaign itself as the object of study.
We retrospectively reconstruct the campaign from the retained human-agent interaction traces, configurations, experiment records, model manifests, and frozen predictions.
The human researcher framed the task, seeded and prioritized modeling hypotheses, revised evaluation policies, imposed generalization and deadline constraints, reviewed and approved the final submission.
The coding agent implemented and orchestrated experiments, proposed follow-up analyses, diagnosed failures, compared candidate models, and assembled the submission package.
This analysis allows us to examine how scientific authority and computational work were distributed, as well as which interventions produced observable changes in the subsequent research trajectory.

We make three contributions.
First, we describe a mixed-initiative QSAR workflow developed under the challenge's staged information releases and time constraints.
Second, we describe the modeling strategy that led to our final ensemble and the lessons learned, distinguishing evidence available at submission time from retrospective insights.
Third, we provide a provenance-based analysis of role allocation, pivotal interactions and unsuccessful modeling decisions.
The present work focuses on a single adaptive trajectory without matched human-only, agent-only, or automated machine learning controls.
It therefore supports conclusions about observable roles and decisions; we do not claim that the collaboration was autonomous, necessary or superior.

\section{Related Work}
\label{sec:related-work}

Efforts toward autonomous agentic discovery in the natural sciences now
include systems for iterative hypothesis development, laboratory-in-the-loop
discovery, and general-purpose biomedical workflow execution such as
Co-Scientist, Robin, and Biomni~\citep{gottweis2026coscientist,ghareeb2026robin,huang2026biomni}.
Recent work has also begun to treat scientific modeling as a mixed-initiative
process rather than a choice between human expertise and full
automation~\citep{xia2026neurosymbolic,borrett2026competing,aliabadi2026chowla}.
In domain-specific data science, AgentDS~\citep{luo2026agentds} compares human-led teams allowed to use AI tools with \textit{post hoc} AI-only baselines, concluding that higher aggregate scores were achieved by collaborative human-AI approaches.
These mixed-initiative studies use interaction excerpts, participant reports, and reconstructed development histories to distinguish human strategic redirection and synthesis from AI-supported hypothesis generation, implementation, and computational verification.

Automated machine learning (AutoML) systematically explores and optimizes model configurations within a predefined search space, including preprocessing, algorithm selection, hyperparameter optimization, and ensembling~\citep{feurer2015autosklearn}.
For QSAR, AMPL ~\citep{minnich2020ampl} integrates data curation, molecular featurization, training, tuning, evaluation, and model serialization, whereas QSARtuna employs Optuna-based optimization to select molecular representations, learning algorithms, and hyperparameters, while supporting uncertainty estimation and model explainability~\citep{mervin2024qsartuna}.
Their scope is model construction for a user-specified prediction task rather than broader scientific strategy, limiting their applicability as the search space grows combinatorially.

In molecular sciences, widely adopted benchmarks such as MoleculeNet and the Therapeutics Data Commons organize curated molecular and therapeutic datasets around task-appropriate splits, metrics, baselines, and evaluation protocols~\citep{wu2018moleculenet,huang2021tdc}.
Blind prediction challenges complement these resources by independently assessing the state of the art in predictive modeling against high-quality, unseen experimental data withheld throughout the submission period~\citep{chodera2026blind}.
The PXR Challenge followed the ASAP-Polaris-OpenADMET Antiviral Challenge and the ExpansionRx-OpenADMET Challenge in OpenADMET's sequence of community blind evaluations~\citep{macdermottopeskin2026challenge,castellanos2026expansionrx,castellanos2026assessing}.
The challenge implemented this framework using experimentally measured PXR activities and staged information releases~\citep{openadmet2026launch,openadmet2026results}.

Our work lies at the intersection of these threads: rather than introducing an automated QSAR optimizer, we analyze how a human researcher and a general-purpose coding agent jointly developed, diagnosed, and prioritized models during a blind ADMET challenge, relating documented interventions to interaction loops.

\section{Method}
\label{sec:method}

\begin{figure}[H]
  \centering
  \includegraphics[width=\textwidth]{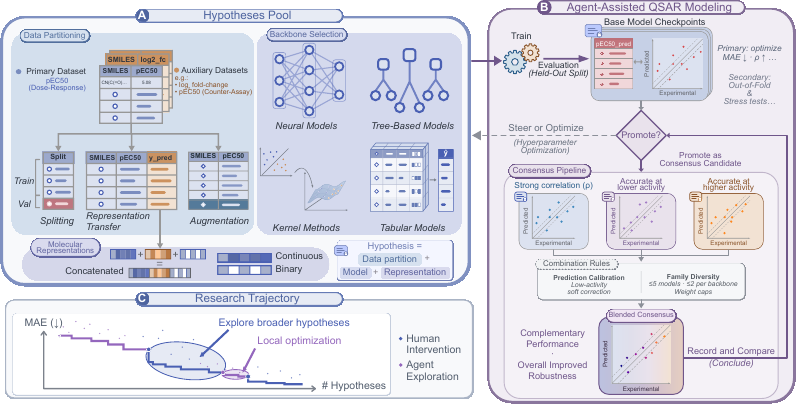}
  \caption{Mixed-initiative modeling workflow.
  (A) The human researcher seeded, prioritized and promoted hypotheses, while (B) a general-purpose coding agent orchestrated the training and evaluation of candidate models.
  Promising models entered a constrained consensus, and (C) the resulting evidence guided the next iteration. }
  \label{fig:iterative-workflow}
\end{figure}

We first define the prediction task, the available data and the challenge evaluation criteria.
We then describe our mixed-initiative modeling workflow summarized in Figure~\ref{fig:iterative-workflow}.
Appendix~\ref{app:extended-challenge-settings} details the evaluation regimes, while Appendix~\ref{app:implementation-details} details the final ensemble model, computational environment, and actor roles.

\paragraph{Challenge Setting.}

The activity track required predicting human PXR induction potency from SMILES strings as \(pEC_{50}=-\log_{10}(EC_{50}\,[\mathrm{M}])\).
In this work, we refer to the intermediate partition released for Phase-2 development as Analog Set~1 (AS1, \(n=253\)) and the partition whose labels remained hidden through final submission as Analog Set~2 (AS2, \(n=260\)).
All 513 test structures were visible from launch, but label access was staged and only the performance on AS2 determined the final activity ranking by MAE, with relative absolute error (RAE), $R^2$, Spearman's $\rho$, and Kendall's $\tau$ reported as secondary evaluation metrics.
Table~\ref{tab:pxr-challenge-data} summarizes the 4,139-compound training set and test partitions, while Appendix~\ref{app:data-statistics} records the assay resources and release chronology.
While this study focuses on our approach and performance, a forthcoming collaborative publication led by the OpenADMET organizers will provide a broader analysis of the challenge.
\begin{table}[H]
  \caption{Primary-assay training and test partitions for the OpenADMET PXR
  activity track. Detailed description of the available data, including auxiliary datasets, are
  described in Appendix~\ref{app:data-statistics}.}
  \label{tab:pxr-challenge-data}
  \centering
  \small
  \setlength{\tabcolsep}{3pt}
  \begin{tabularx}{\textwidth}{@{}>{\raggedright\arraybackslash}p{0.20\textwidth}
    >{\raggedleft\arraybackslash}p{0.06\textwidth}
    >{\raggedright\arraybackslash}p{0.37\textwidth}
    >{\raggedright\arraybackslash}X@{}}
    \toprule
    \textbf{Partition} & \(\boldsymbol{n}\) & \textbf{Available Resource} & \textbf{Development/Evaluation Role} \\
    \midrule
    Primary-assay training set
      & 4,139
      & SMILES, \(pEC_{50}\), \(E_{\max}\), Fit uncertainty
      & Initial supervised model development \\
    \addlinespace[3pt]
    Analog Set 1 (AS1)
      & 253
      & \textit{Phase 1:} SMILES\newline \textit{Phase 2:} \(pEC_{50}\), \(E_{\max}\), Fit uncertainty
      & Feedback \& Adaptation \\
    \addlinespace[3pt]
    Analog Set 2 (AS2)
      & 260
      & SMILES
      & Final activity ranking by MAE \\
    \bottomrule
  \end{tabularx}
\end{table}

\paragraph{Mixed-Initiative Research Loop.}
The workflow described in Figure~\ref{fig:iterative-workflow} paired a human researcher with a general-purpose coding agent operating directly in the project workspace and high-performance computing (HPC) environment described in Appendix~\ref{app:agentic-environment}.
Here, a \emph{base model} is the complete configuration of training-data, feature representation, model backbone, and validation protocol.
All task-specific labels and auxiliary assay measurements in the retained submission originate from challenge releases; no proprietary data were used.
Either actor could suggest an experiment or nominate a candidate \emph{base model} for the consensus-model pool, while the human retained authority over priorities, risk constraints, and final modeling choices.
The agent implemented the code to train the selected \emph{base models}, launched hyperparameter optimization in the background, evaluated frozen predictions and returned comparative conclusions for the next decision.
Appendix~\ref{app:role-taxonomy} further describes the roles and authority boundaries.

The search pursued three linked objectives.
First, it trained individual \emph{base models} to obtain strong baseline performance.
Second, bounded hyperparameter optimization (HPO) searches further refined promising \emph{base models} without exhaustively retraining every configuration.
Third, it constructed consensus predictions under human-defined size, family-diversity, and generalization constraints.
To fit the final consensus weights, we used training-set out-of-fold predictions for compounds selected by similarity to the visible AS2 compounds.
The agent proposed candidate model pools and aggregation weights, while consensus model selection combined held-out validation performance with heuristic assessments of complementarity and overfitting risk. 
To limit the complexity and encourage diversity of the final ensemble, the human arbitrarily imposed a cap of five base models, with at most two sharing the same backbone.

Our campaign was conducted through a single, continuous agent interaction without a dedicated persistent-memory architecture. 
The agent was instructed to maintain Markdown progress logs and save checkpoints for each \emph{base model}, together with their evaluation manifests. 
These logs supported continuity following context-window compaction, while model configurations, predictions, and evaluation scores remained the authoritative experimental records. 
The agent configuration is detailed in Appendix~\ref{app:general-purpose-coding-agent}.
We did not assess the causal contributions of individual configuration parameters or use these records as a cross-session learning mechanism.

\section{Results}
\label{sec:results}

\paragraph{Challenge Performance.}

\begin{figure}[!htbp]
  \centering
  \includegraphics[width=0.8\textwidth]{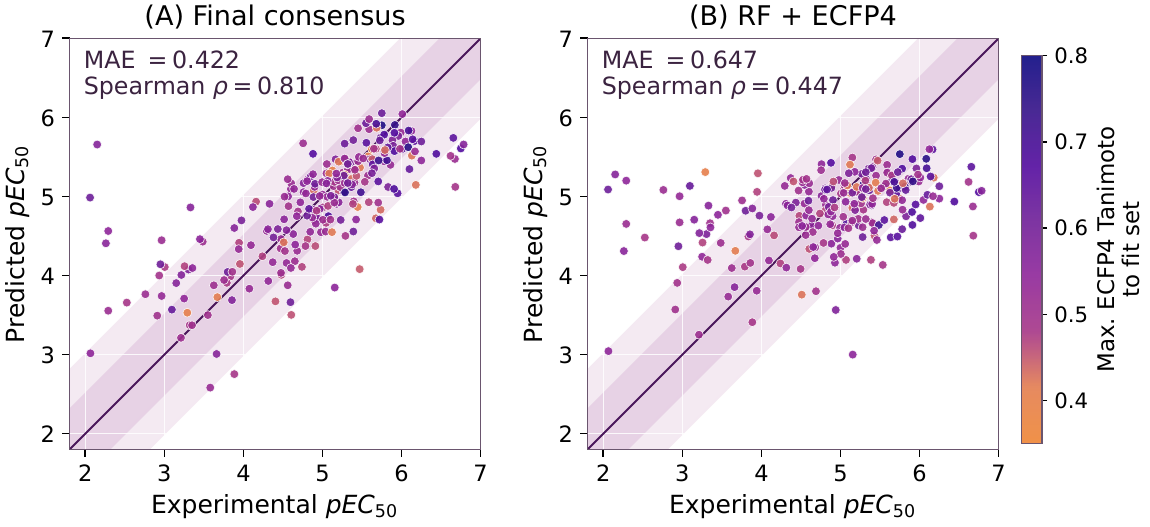}
  \caption{Predicted versus experimental AS2 \(pEC_{50}\) (\(n=260\)) for (A) our final consensus and (B) a random forest (RF) baseline using extended-connectivity fingerprints of diameter 4 (ECFP4), with predictions averaged across three random seeds.
  Colors indicate maximum ECFP4 Tanimoto similarity to the fit set.
  Margins indicate absolute errors within 0.5 and 1.0 log units.}
  \label{fig:final-as2-predictions}
\end{figure}

\begin{figure}[!htbp]
  \centering
  \includegraphics[width=\textwidth]{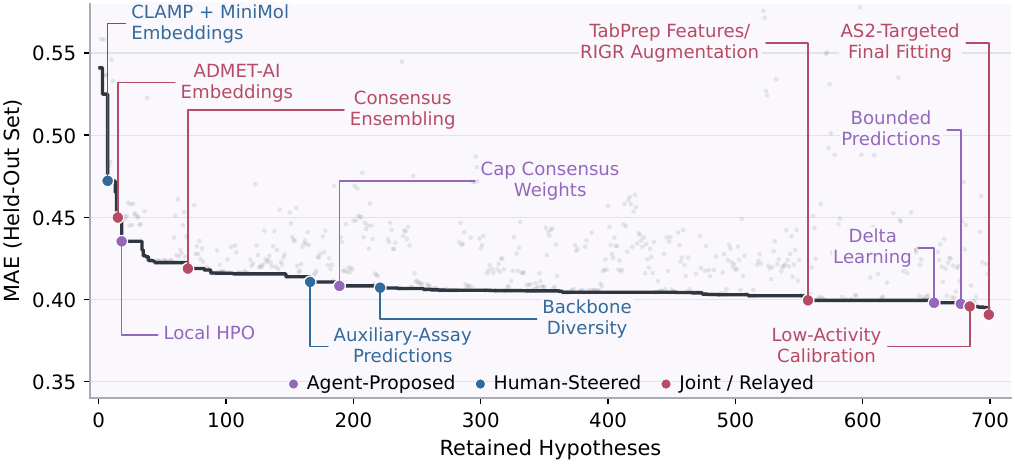}
  \caption{\textbf{Research trajectory.} Retained sample of 699 scored \emph{base} and \emph{consensus} models.
  For readability, we show only a subset of all scored models in the retained trace and omit the less informative ones, such as different hyperparameter settings for a given model.
  Gray points show MAE on AS1 and the black line indicates the best score so far. 
  Colored markers denote human-steered, agent-proposed, or joint/relayed directions.}
  \label{fig:research-trajectory}
\end{figure}

The organizer's final evaluation ranked our activity entry 13th among 100 evaluated final activity entries and assigned it to Tier~1 under its testing procedure.
On the 260 AS2 compounds, the results reported MAE \(0.4221\pm0.0285\) and Spearman correlation \(0.8067\pm0.0270\), where the displayed dispersions arise from bootstrap resampling for statistical inference~\citep{openadmet2026results}.
Table~\ref{tab:final-activity-leaderboard} reports all public leaderboard metrics for the Tier 1 (ranks 1--28).

Figure~\ref{fig:final-as2-predictions} compares our final consensus predictions with the experimental AS2 labels, released after the competition ended.
Point color denotes maximum ECFP4 Tanimoto similarity to the 4,392-compound fit set~\citep{rogers2010ecfp,bajusz2015tanimoto}.
The scatter shows compression toward the middle of the observed \(pEC_{50}\) range: low-activity compounds tend to be overpredicted, whereas high-activity compounds tend to be underpredicted.
This is consistent with the organizers' observation of a similar error pattern across all Tier~1 submissions.
Beyond experimental noise, the organizers' identified activity cliffs---structurally similar compound pairs with large potency differences---as a plausible explanation on why some low-activity compounds were harder to accurately predict~\citep{stumpfe2019activitycliffs,openadmet2026retrospective}.
As this behavior applies to all submissions, the source of this compression remains unresolved and cannot be attributed to our mixed-initiative workflow.
The final consensus used challenge-provided assay data and publicly available pretrained representations, but we did not make use of proprietary data.
The leaderboard records proprietary-data use for some higher-ranked entries, but other variable modeling choices prevent attributing rank differences to data access alone~\citep{openadmet2026leaderboard}.

The final ensemble model combined two radial-basis-function support-vector regressors (RBF-SVRs), two tabular models (TabM), and one tree-based model (LightGBM) using partly distinct learned representations and molecular descriptors~\citep{drucker1996support,gorishniy2025tabm,ke2017lightgbm}.
Appendix~\ref{app:final-model-specification} provides a more detailed individual model and consensus specification.
During development, several ensembled models reduced MAE on held-out partitions even when one member was weaker in isolation, motivating selection for complementary model ensembling.
These comparisons constitute adaptive development evidence rather than independent validation.

Among the approaches explored, transfer-learned molecular representations and multi-fidelity features improved predictive performance, whereas incorporating counter-assay data and applying data augmentation yielded inconsistent benefits.
Appendix~\ref{app:transfer-strategies} summarizes other data- and feature-augmentation hypotheses explored during development.

\paragraph{Pivotal Interactions:}
Figure~\ref{fig:research-trajectory} reconstructs the development trajectory on the adaptively reused AS1 set.
We observe that early human interventions led to rapid improvements, while later decisions only marginally improved performance.
This suggests some initial human bias while the exploratory phase yielded diminishing returns of repeated local search on a fixed objective.
Interestingly, we also note that when a direction largely decreased performance, the research trajectory did not commit to these hypotheses but instead returned to the previous best configuration.
Consistent with previous studies, a general observation is that the agent explored local variants within a supplied objective, but struggled to determine when the objective itself should change~\citep{xia2026neurosymbolic,borrett2026competing}.

We non-exhaustively describe below four interactions for which the trace links a human intent, an agent or automated action and a subsequent decision.
Appendix~\ref{app:example-research-pivots} presents excerpts from these four interactions, while Appendices~\ref{app:development-exchanges} and~\ref{app:example-failure-modes} provide further examples of hypotheses attempted during development and error correction, respectively.

{\leftskip=1.5em \parindent=-1.5em
\textbullet\ \textbf{Evaluation objective:} As the AS1 labels were available, the human decided to use these as held-out data instead of out-of-fold splits from the training set. The agent implemented the change while retaining OOF and stress-holdout checks as guardrails, leading to two comparison axes.\par}

{\leftskip=1.5em \parindent=-1.5em
\textbullet\ \textbf{Prediction complementarity:} The human initiated a bounded search on model ensembling. The agent identified a blend that outperformed individual members, redirecting development from single-model ranking toward complementary prediction errors.\par}

{\leftskip=1.5em \parindent=-1.5em
\textbullet\ \textbf{Overfitting risk \& generalization:} Approaching the deadline, the human prioritized robustness over marginal MAE improvements. The agent corrected the analysis to reflect this shift.\par}

{\leftskip=1.5em \parindent=-1.5em
\textbullet\ \textbf{Final fitting:} The human asked the agent to use the AS2 structures to guide the final ensemble search. The agent compared weighting schemes using out-of-fold predictions for the 435 training compounds most similar to AS2. The human then authorized the final refit on Training+AS1.\par}

Across the retained interactions, the researcher set or reframed objectives and retained final authority, while the coding agent implemented and debugged local variants.
Appendix~\ref{app:role-taxonomy} formalizes these authority boundaries.
Under the time and compute budget constraints of the blind challenge, ablated analyses (e.g., actor-removal or fixed-budget replays) cannot be reconstructed after unblinding.
This allocation is therefore descriptive and does not identify a counterfactual score or establish that any actor was causally necessary.

\section{Conclusion}
\label{sec:conclusion}

We presented a mixed-initiative workflow that combines human scientific steering, agentic implementation, and targeted AutoML for QSAR modeling.
Across an approximately 12-day challenge-participation window,  the resulting consensus ranked 13th among 100 evaluated activity entries, was placed in Tier~1, with an MAE of \(0.4221 \pm 0.0285\) without proprietary data.
The interaction trace illustrates a complementary division of labor: the agent repeatedly implemented and explored local hypotheses, while the human supplied domain knowledge, redirected unproductive searches, and retained final decision authority.
Although adaptive validation and the absence of controlled replays preclude causal claims about acceleration or actor necessity, this case study demonstrates the competitive potential of human--AI collaboration for bridging expert knowledge and agentic automation in QSAR modeling.
Future studies should quantify when this collaboration improves research speed, reliability, and predictive performance.

\begin{ack}
\vspace{-\baselineskip}
This work was partially funded by the Horizon Europe funding programme under the Marie Sklodowska-Curie Actions Doctoral Networks grant agreement ``LowDataML'', no.~101226058.
We thank Maria A. Castellanos for carefully reading the manuscript.
\end{ack}

\section*{References}
\medskip

{
\small
\raggedright
\renewcommand{\bibsection}{}
\bibliographystyle{plainnat}
\bibliography{references}

\begin{thebibliography}{47}
\providecommand{\natexlab}[1]{#1}
\providecommand{\url}[1]{\texttt{#1}}
\expandafter\ifx\csname urlstyle\endcsname\relax
  \providecommand{\doi}[1]{doi: #1}\else
  \providecommand{\doi}{doi: \begingroup \urlstyle{rm}\Url}\fi

\bibitem[Aliabadi et~al.(2026)Aliabadi, Driscoll, Krop, Sirkovic, Sullivan, and
  Vedadi]{aliabadi2026chowla}
Mohsen Aliabadi, Keith Driscoll, Elliot Krop, Petar Sirkovic, Everett Sullivan,
  and Elahe Vedadi.
\newblock Extremal {Chowla} sets and their linear analogues: A human-{AI}
  mathematical investigation using {Co-Scientist}.
\newblock \emph{arXiv preprint arXiv:2607.24847}, 2026.
\newblock \doi{10.48550/arXiv.2607.24847}.
\newblock URL \url{https://arxiv.org/abs/2607.24847}.

\bibitem[Bajusz et~al.(2015)Bajusz, R{\'a}cz, and
  H{\'e}berger]{bajusz2015tanimoto}
D{\'a}vid Bajusz, Anita R{\'a}cz, and K{\'a}roly H{\'e}berger.
\newblock Why is {Tanimoto} index an appropriate choice for fingerprint-based
  similarity calculations?
\newblock \emph{Journal of Cheminformatics}, 7\penalty0 (1):\penalty0 20, 2015.
\newblock \doi{10.1186/s13321-015-0069-3}.
\newblock URL \url{https://doi.org/10.1186/s13321-015-0069-3}.

\bibitem[Benjamini and Hochberg(1995)]{benjamini1995controlling}
Yoav Benjamini and Yosef Hochberg.
\newblock Controlling the false discovery rate: A practical and powerful
  approach to multiple testing.
\newblock \emph{Journal of the Royal Statistical Society: Series B
  (Methodological)}, 57\penalty0 (1):\penalty0 289--300, 1995.
\newblock \doi{10.1111/j.2517-6161.1995.tb02031.x}.

\bibitem[Borrett et~al.(2026)Borrett, Xu, Nilipour, Bolliet, Pierre, Allys,
  Lecat, Dai, Chang, and Bhimji]{borrett2026competing}
Thomas Borrett, Licong Xu, Andy Nilipour, Boris Bolliet, Sebastien Pierre,
  Erwan Allys, Celia Lecat, Biwei Dai, Po-Wen Chang, and Wahid Bhimji.
\newblock Competing with {AI} scientists: Agent-driven approach to astrophysics
  research.
\newblock \emph{arXiv preprint arXiv:2604.09621}, 2026.
\newblock \doi{10.48550/arXiv.2604.09621}.
\newblock URL \url{https://arxiv.org/abs/2604.09621}.

\bibitem[Burns et~al.(2026)Burns, Zalte, Abreu, Sieg, Feldmann, Mathea, and
  Green]{burns2026chemeleon}
Jackson~W. Burns, Akshat~Shirish Zalte, Charlles R.~A. Abreu, Jochen Sieg,
  Christian Feldmann, Miriam Mathea, and William~H. Green.
\newblock Deep learning foundation models for low-data regimes from classical
  molecular descriptors.
\newblock \emph{Journal of Chemical Information and Modeling}, 66\penalty0
  (17):\penalty0 10692--10701, 2026.
\newblock \doi{10.1021/acs.jcim.6c01546}.
\newblock URL \url{https://doi.org/10.1021/acs.jcim.6c01546}.

\bibitem[Buterez et~al.(2024)Buterez, Janet, Kiddle, Oglic, and
  Li{\`o}]{buterez_multifidelity_2024}
David Buterez, Jon~Paul Janet, Steven~J. Kiddle, Dino Oglic, and Pietro
  Li{\`o}.
\newblock Transfer learning with graph neural networks for improved molecular
  property prediction in the multi-fidelity setting.
\newblock \emph{Nature Communications}, 15\penalty0 (1):\penalty0 1517, 2024.
\newblock \doi{10.1038/s41467-024-45566-8}.
\newblock URL \url{https://doi.org/10.1038/s41467-024-45566-8}.

\bibitem[Castellanos et~al.(2026{\natexlab{a}})Castellanos, MacDermott-Opeskin,
  Ainsley, and Walters]{castellanos2026expansionrx}
Maria Castellanos, Hugo MacDermott-Opeskin, Jon Ainsley, and Pat Walters.
\newblock Lessons learned from the {OpenADMET}--{ExpansionRx} blind challenge.
\newblock OpenADMET blog post, 2026{\natexlab{a}}.
\newblock URL
  \url{https://openadmet.ghost.io/lessons-learned-from-the-openadmet-expansionrx-blind-challenge/}.
\newblock Archived on Zenodo at \url{https://doi.org/10.5281/zenodo.21784567};
  accessed 30 August 2026.

\bibitem[Castellanos et~al.(2026{\natexlab{b}})Castellanos, Swain, and
  MacDermott-Opeskin]{openadmet2026retrospective}
Maria Castellanos, Jon Swain, and Hugo MacDermott-Opeskin.
\newblock {Don't Look Back in Error: What We Learned Predicting PXR Induction
  (Part I)}.
\newblock OpenADMET blog post, 2026{\natexlab{b}}.
\newblock URL
  \url{https://openadmet.ghost.io/dont-look-back-in-error-what-we-learned-predicting-pxr-induction-part-i/}.
\newblock Published 27 August 2026; archived on Zenodo at
  \url{https://doi.org/10.5281/zenodo.22103683}; accessed 30 August 2026.

\bibitem[Castellanos et~al.(2026{\natexlab{c}})Castellanos, MacDermott-Opeskin,
  Ainsley, Swain, Colby, West, Channing, Good, Bourque, Vogeti,
  et~al.]{castellanos2026assessing}
Maria~A. Castellanos, Hugo MacDermott-Opeskin, Jon Ainsley, Jonathan~A. Swain,
  Sean Colby, Devany West, Georgia Channing, Andrew Good, Elyse Bourque,
  Lakshminarayana Vogeti, et~al.
\newblock Assessing the state of the art in {ADMET} prediction: Lessons from
  the {OpenADMET-ExpansionRx} community blind challenge.
\newblock \emph{ChemRxiv}, 2026{\natexlab{c}}.
\newblock \doi{10.26434/chemrxiv.15009342/v2}.
\newblock URL \url{https://doi.org/10.26434/chemrxiv.15009342/v2}.
\newblock Preprint, version 2.

\bibitem[Chodera et~al.(2026)Chodera, Walters, Kosuri, and
  Fraser]{chodera2026blind}
John~D. Chodera, W.~Patrick Walters, Sriram Kosuri, and James~S. Fraser.
\newblock Blind challenges let us see the path forward for predictive models.
\newblock \emph{Journal of Chemical Information and Modeling}, 66\penalty0
  (4):\penalty0 1947--1949, 2026.
\newblock \doi{10.1021/acs.jcim.6c00205}.
\newblock URL \url{https://doi.org/10.1021/acs.jcim.6c00205}.

\bibitem[Drucker et~al.(1996)Drucker, Burges, Kaufman, Smola, and
  Vapnik]{drucker1996support}
Harris Drucker, Christopher J.~C. Burges, Linda Kaufman, Alex~J. Smola, and
  Vladimir Vapnik.
\newblock Support vector regression machines.
\newblock In Michael~C. Mozer, Michael~I. Jordan, and Thomas Petsche, editors,
  \emph{Advances in Neural Information Processing Systems}, volume~9, pages
  155--161, Cambridge, MA, 1996. MIT Press.
\newblock ISBN 978-0-262-10065-6.
\newblock URL
  \url{https://proceedings.neurips.cc/paper_files/paper/1996/hash/d38901788c533e8286cb6400b40b386d-Abstract.html}.

\bibitem[Feurer et~al.(2015)Feurer, Klein, Eggensperger, Springenberg, Blum,
  and Hutter]{feurer2015autosklearn}
Matthias Feurer, Aaron Klein, Katharina Eggensperger, Jost~Tobias Springenberg,
  Manuel Blum, and Frank Hutter.
\newblock Efficient and robust automated machine learning.
\newblock In \emph{Advances in Neural Information Processing Systems},
  volume~28, pages 2962--2970. Curran Associates, Inc., 2015.
\newblock URL
  \url{https://proceedings.neurips.cc/paper_files/paper/2015/hash/11d0e6287202fced83f79975ec59a3a6-Abstract.html}.

\bibitem[Fischer et~al.(2025)Fischer, Southiratn, Triki, and
  Cedeno]{fischer2025deep}
Ya{\"e}lle Fischer, Thibaud Southiratn, Dhoha Triki, and Ruel Cedeno.
\newblock Deep learning vs classical methods in potency and {ADME} prediction:
  Insights from a computational blind challenge.
\newblock \emph{Journal of Chemical Information and Modeling}, 65\penalty0
  (24):\penalty0 13115--13131, 2025.
\newblock \doi{10.1021/acs.jcim.5c01982}.
\newblock URL \url{https://doi.org/10.1021/acs.jcim.5c01982}.

\bibitem[Fraser et~al.(2026)Fraser, Edgar, Handly, Kosuri, Chodera, Murcko, and
  Walters]{fraser2026avoidome}
James~S. Fraser, Steven Edgar, L.~Naomi Handly, Sriram Kosuri, John~D. Chodera,
  Mark Murcko, and W.~Patrick Walters.
\newblock Mapping the avoid-ome: A systematic open-science approach to
  predictive {ADMET}.
\newblock \emph{Nature Communications}, 17\penalty0 (1):\penalty0 4644, 2026.
\newblock \doi{10.1038/s41467-026-73410-8}.
\newblock URL \url{https://doi.org/10.1038/s41467-026-73410-8}.

\bibitem[Ghareeb et~al.(2026)Ghareeb, Chang, Mitchener, Yiu, Szostkiewicz,
  Shved, Gyimesi, Laurent, Wright, Razzak, White, Finnemann, Hinks, and
  Rodriques]{ghareeb2026robin}
Ali~E. Ghareeb, Benjamin Chang, Ludovico Mitchener, Angela Yiu, Caralyn~J.
  Szostkiewicz, Dmytro Shved, Gavin~J. Gyimesi, Jon~M. Laurent, Samantha~M.
  Wright, Muhammed~T. Razzak, Andrew~D. White, Silvia~C. Finnemann, Michaela~M.
  Hinks, and Samuel~G. Rodriques.
\newblock A multi-agent system for automating scientific discovery.
\newblock \emph{Nature}, 655:\penalty0 497--505, 2026.
\newblock \doi{10.1038/s41586-026-10652-y}.
\newblock URL \url{https://doi.org/10.1038/s41586-026-10652-y}.

\bibitem[Ghiandoni and Caldeweyher(2023)]{ghiandoni2023jazzy}
Gian~Marco Ghiandoni and Eike Caldeweyher.
\newblock Fast calculation of hydrogen-bond strengths and free energy of
  hydration of small molecules.
\newblock \emph{Scientific Reports}, 13\penalty0 (1):\penalty0 4143, 2023.
\newblock \doi{10.1038/s41598-023-30089-x}.
\newblock URL \url{https://doi.org/10.1038/s41598-023-30089-x}.

\bibitem[Gorishniy et~al.(2025)Gorishniy, Kotelnikov, and
  Babenko]{gorishniy2025tabm}
Yury Gorishniy, Akim Kotelnikov, and Artem Babenko.
\newblock {TabM}: Advancing tabular deep learning with parameter-efficient
  ensembling.
\newblock In \emph{The Thirteenth International Conference on Learning
  Representations}, 2025.
\newblock URL
  \url{https://proceedings.iclr.cc/paper_files/paper/2025/hash/c1ba41c694834aeef91ae161711d4939-Abstract-Conference.html}.

\bibitem[Gottweis et~al.(2026)Gottweis, Weng, Daryin, Tu, Sirkovic, Myaskovsky,
  Glowaty, Weissenberger, Orlandi, Popovici, Palepu, Rong, Tanno, Saab, Zhang,
  Blum, Carroll, Kulkarni, Toma{\v{s}}ev, Zverinski, Rendulic, Vedadi, Hasler,
  Rimanic, Boia, Budiselic, Feinstein, Bellaiche, Sheffer, Freyberg, Ratcliff,
  Bertolli, Chou, Hassidim, Gokturk, Vahdat, Guan, Dhillon, Vaishnav, Lee,
  Costa, Penad{\'e}s, Peltz, Matias, Manyika, Hassabis, Xu, Kohli, Pawlosky,
  Karthikesalingam, and Natarajan]{gottweis2026coscientist}
Juraj Gottweis, Wei-Hung Weng, Alexander Daryin, Tao Tu, Petar Sirkovic, Artiom
  Myaskovsky, Grzegorz Glowaty, Felix Weissenberger, Alessio Orlandi, Dan
  Popovici, Anil Palepu, Keran Rong, Ryutaro Tanno, Khaled Saab, Fan Zhang,
  Jacob Blum, Andrew Carroll, Kavita Kulkarni, Nenad Toma{\v{s}}ev, Dina
  Zverinski, Ivor Rendulic, Elahe Vedadi, Florian Hasler, Luka Rimanic, Marina
  Boia, Ivan Budiselic, Ben Feinstein, Mathias Bellaiche, Tom Sheffer, Jan
  Freyberg, Jeremy Ratcliff, Ottavia Bertolli, Katherine Chou, Avinatan
  Hassidim, Burak Gokturk, Amin Vahdat, Yuan Guan, Vikram Dhillon,
  Eeshit~Dhaval Vaishnav, Byron Lee, Tiago R.~D. Costa, Jos{\'e}~R.
  Penad{\'e}s, Gary Peltz, Yossi Matias, James Manyika, Demis Hassabis, Yunhan
  Xu, Pushmeet Kohli, Annalisa Pawlosky, Alan Karthikesalingam, and Vivek
  Natarajan.
\newblock Accelerating scientific discovery with {Co-Scientist}.
\newblock \emph{Nature}, 655:\penalty0 487--496, 2026.
\newblock \doi{10.1038/s41586-026-10644-y}.
\newblock URL \url{https://doi.org/10.1038/s41586-026-10644-y}.

\bibitem[Graff et~al.(2026)Graff, Morgan, Burns, Doner, Li, Li, Manu, Menon,
  Pang, Wu, Zalte, Zheng, Coley, Green, and Greenman]{graff2026chempropv2}
David~E. Graff, Nathan~K. Morgan, Jackson~W. Burns, Anna~C. Doner, Brian Li,
  Shih-Cheng Li, Joel Manu, Angiras Menon, Hao-Wei Pang, Haoyang Wu,
  Akshat~Shirish Zalte, Jonathan~W. Zheng, Connor~W. Coley, William~H. Green,
  and Kevin~P. Greenman.
\newblock {Chemprop} v2: An efficient, modular machine learning package for
  chemical property prediction.
\newblock \emph{Journal of Chemical Information and Modeling}, 66\penalty0
  (1):\penalty0 28--33, 2026.
\newblock \doi{10.1021/acs.jcim.5c02332}.
\newblock URL \url{https://doi.org/10.1021/acs.jcim.5c02332}.

\bibitem[Huang et~al.(2021)Huang, Fu, Gao, Zhao, Roohani, Leskovec, Coley,
  Xiao, Sun, and Zitnik]{huang2021tdc}
Kexin Huang, Tianfan Fu, Wenhao Gao, Yue Zhao, Yusuf Roohani, Jure Leskovec,
  Connor~W. Coley, Cao Xiao, Jimeng Sun, and Marinka Zitnik.
\newblock {Therapeutics Data Commons}: Machine learning datasets and tasks for
  drug discovery and development.
\newblock In Joaquin Vanschoren and Sai-Kit Yeung, editors, \emph{Proceedings
  of the Neural Information Processing Systems Track on Datasets and
  Benchmarks}, volume~1, 2021.
\newblock URL
  \url{https://datasets-benchmarks-proceedings.neurips.cc/paper_files/paper/2021/hash/4c56ff4ce4aaf9573aa5dff913df997a-Abstract-round1.html}.

\bibitem[Huang et~al.(2026)Huang, Zhang, Wang, Qu, Lu, Li, Roohani, Qiu, Cao,
  Li, Zhang, Yin, Wierenga, Kavi, Liu, She, Marwaha, Carter, Zhou, Wheeler,
  Bernstein, Wang, He, Zhou, Snyder, Cong, Regev, and
  Leskovec]{huang2026biomni}
Kexin Huang, Serena Zhang, Hanchen Wang, Yuanhao Qu, Yingzhou Lu, Ryan Li,
  Yusuf Roohani, Lin Qiu, Shiyi Cao, Gavin Li, Junze Zhang, Di~Yin, Rick
  Wierenga, Deniz Kavi, Sherry Liu, Tianwei She, Shruti Marwaha, Jennefer~N.
  Carter, Xin Zhou, Matthew~T. Wheeler, Jonathan~A. Bernstein, Mengdi Wang,
  Peng He, Jingtian Zhou, Michael~P. Snyder, Le~Cong, Aviv Regev, and Jure
  Leskovec.
\newblock Autonomous biomedical research with an artificial intelligence agent.
\newblock \emph{Science}, 393\penalty0 (6813):\penalty0 eadz4351, 2026.
\newblock \doi{10.1126/science.adz4351}.
\newblock URL \url{https://doi.org/10.1126/science.adz4351}.

\bibitem[I{\c{s}}{\i}k et~al.(2021)I{\c{s}}{\i}k, Rustenburg, Rizzi, Gunner,
  Mobley, and Chodera]{isik2021sampl6}
Mehtap I{\c{s}}{\i}k, Ari{\"e}n~S. Rustenburg, Andrea Rizzi, M.~R. Gunner,
  David~L. Mobley, and John~D. Chodera.
\newblock Overview of the {SAMPL6} {pKa} challenge: Evaluating small molecule
  microscopic and macroscopic {pKa} predictions.
\newblock \emph{Journal of Computer-Aided Molecular Design}, 35\penalty0
  (2):\penalty0 131--166, 2021.
\newblock \doi{10.1007/s10822-020-00362-6}.
\newblock URL \url{https://doi.org/10.1007/s10822-020-00362-6}.

\bibitem[Ke et~al.(2017)Ke, Meng, Finley, Wang, Chen, Ma, Ye, and
  Liu]{ke2017lightgbm}
Guolin Ke, Qi~Meng, Thomas Finley, Taifeng Wang, Wei Chen, Weidong Ma, Qiwei
  Ye, and Tie-Yan Liu.
\newblock {LightGBM}: A highly efficient gradient boosting decision tree.
\newblock In Isabelle Guyon, Ulrike von Luxburg, Samy Bengio, Hanna Wallach,
  Rob Fergus, S.~V.~N. Vishwanathan, and Roman Garnett, editors, \emph{Advances
  in Neural Information Processing Systems}, volume~30, pages 3146--3154.
  Curran Associates, Inc., 2017.
\newblock URL
  \url{https://proceedings.neurips.cc/paper_files/paper/2017/hash/6449f44a102fde848669bdd9eb6b76fa-Abstract.html}.

\bibitem[Kl{\"a}ser et~al.(2024)Kl{\"a}ser, Banaszewski, Maddrell-Mander,
  McLean, M{\"u}ller, Parviz, Huang, and Fitzgibbon]{klaser2024minimol}
Kerstin Kl{\"a}ser, B{\l}a{\.z}ej Banaszewski, Samuel Maddrell-Mander, Callum
  McLean, Luis M{\"u}ller, Ali Parviz, Shenyang Huang, and Andrew Fitzgibbon.
\newblock {MiniMol}: A parameter-efficient foundation model for molecular
  learning.
\newblock \emph{arXiv preprint arXiv:2404.14986}, 2024.
\newblock \doi{10.48550/arXiv.2404.14986}.
\newblock URL \url{https://arxiv.org/abs/2404.14986}.
\newblock Spotlight at the ICML 2024 Workshop on Accessible and Efficient
  Foundation Models for Biological Discovery.

\bibitem[Kryshtafovych et~al.(2023)Kryshtafovych, Schwede, Topf, Fidelis, and
  Moult]{kryshtafovych2023casp15}
Andriy Kryshtafovych, Torsten Schwede, Maya Topf, Krzysztof Fidelis, and John
  Moult.
\newblock Critical assessment of methods of protein structure prediction
  ({CASP})---round {XV}.
\newblock \emph{Proteins: Structure, Function, and Bioinformatics}, 91\penalty0
  (12):\penalty0 1539--1549, 2023.
\newblock \doi{10.1002/prot.26617}.
\newblock URL \url{https://doi.org/10.1002/prot.26617}.

\bibitem[Li et~al.(2024)Li, Ackloo, Arrowsmith, et~al.]{li2024cache1}
Fengling Li, Suzanne Ackloo, Cheryl~H. Arrowsmith, et~al.
\newblock {CACHE} challenge {\#}1: Targeting the {WDR} domain of {LRRK2}, a
  {Parkinson's} disease associated protein.
\newblock \emph{Journal of Chemical Information and Modeling}, 64\penalty0
  (22):\penalty0 8521--8536, 2024.
\newblock \doi{10.1021/acs.jcim.4c01267}.
\newblock URL \url{https://doi.org/10.1021/acs.jcim.4c01267}.

\bibitem[Luo et~al.(2026)Luo, Du, Xian, Specht, Tian, Wang, Bi, Fleming, Kundu,
  Srinivasa, Hong, Zhang, Li, Jones, and Ding]{luo2026agentds}
An~Luo, Jin Du, Xun Xian, Robert Specht, Fangqiao Tian, Ganghua Wang, Xuan Bi,
  Charles Fleming, Ashish Kundu, Jayanth Srinivasa, Mingyi Hong, Rui Zhang,
  Tianxi Li, Galin Jones, and Jie Ding.
\newblock {AgentDS} technical report: Benchmarking the future of human-{AI}
  collaboration in domain-specific data science.
\newblock \emph{arXiv preprint arXiv:2603.19005}, 2026.
\newblock \doi{10.48550/arXiv.2603.19005}.
\newblock URL \url{https://arxiv.org/abs/2603.19005}.

\bibitem[MacDermott-Opeskin et~al.(2026{\natexlab{a}})MacDermott-Opeskin,
  Castellanos, and Swain]{openadmet2026evaluator}
Hugo MacDermott-Opeskin, Maria Castellanos, and Jon Swain.
\newblock {OpenADMET/PXR-Challenge-Tutorial}: v0.1.0.
\newblock Zenodo software release, 2026{\natexlab{a}}.
\newblock URL
  \url{https://github.com/OpenADMET/PXR-Challenge-Tutorial/tree/v0.1.0/evaluation}.
\newblock Version v0.1.0; \url{https://doi.org/10.5281/zenodo.21504226};
  accessed 26 August 2026.

\bibitem[MacDermott-Opeskin et~al.(2026{\natexlab{b}})MacDermott-Opeskin,
  Swain, Simpkins, Jiang, Sabaat, Warnerford-Thompson, Correy, Gupta, and
  Walters]{openadmet2026launch}
Hugo MacDermott-Opeskin, Jon Swain, Scott Simpkins, Bryan Jiang, Sam Sabaat,
  Robert Warnerford-Thompson, Galen Correy, Nikhil Gupta, and Pat Walters.
\newblock {Predicting PXR Induction - We have liftoff}.
\newblock OpenADMET blog post, 2026{\natexlab{b}}.
\newblock URL
  \url{https://openadmet.ghost.io/predicting-pxr-induction-we-have-liftoff/}.
\newblock Archived on Zenodo at \url{https://doi.org/10.5281/zenodo.21785012};
  accessed 26 August 2026.

\bibitem[MacDermott-Opeskin
  et~al.(2026{\natexlab{c}})]{macdermottopeskin2026challenge}
Hugo MacDermott-Opeskin et~al.
\newblock A computational community blind challenge on pan-coronavirus drug
  discovery data.
\newblock \emph{Journal of Chemical Information and Modeling}, 66\penalty0
  (6):\penalty0 3129--3149, 2026{\natexlab{c}}.
\newblock \doi{10.1021/acs.jcim.5c02106}.
\newblock URL \url{https://doi.org/10.1021/acs.jcim.5c02106}.

\bibitem[Mervin et~al.(2024)Mervin, Voronov, Kabeshov, and
  Engkvist]{mervin2024qsartuna}
Lewis~H. Mervin, Alexey Voronov, Mikhail Kabeshov, and Ola Engkvist.
\newblock {QSARtuna}: An automated {QSAR} modeling platform for molecular
  property prediction in drug design.
\newblock \emph{Journal of Chemical Information and Modeling}, 64\penalty0
  (14):\penalty0 5365--5374, 2024.
\newblock \doi{10.1021/acs.jcim.4c00457}.
\newblock URL \url{https://doi.org/10.1021/acs.jcim.4c00457}.

\bibitem[Minnich et~al.(2020)Minnich, McLoughlin, Tse, Deng, Weber, Murad,
  Madej, Ramsundar, Rush, Calad-Thomson, Brase, and Allen]{minnich2020ampl}
Amanda~J. Minnich, Kevin McLoughlin, Margaret Tse, Jason Deng, Andrew Weber,
  Neha Murad, Benjamin~D. Madej, Bharath Ramsundar, Tom Rush, Stacie
  Calad-Thomson, Jim Brase, and Jonathan~E. Allen.
\newblock {AMPL}: A data-driven modeling pipeline for drug discovery.
\newblock \emph{Journal of Chemical Information and Modeling}, 60\penalty0
  (4):\penalty0 1955--1968, 2020.
\newblock \doi{10.1021/acs.jcim.9b01053}.
\newblock URL \url{https://doi.org/10.1021/acs.jcim.9b01053}.

\bibitem[{OpenADMET Consortium}(2026{\natexlab{a}})]{openadmet2026dataset}
{OpenADMET Consortium}.
\newblock {PXR Challenge Train/Test Dataset}.
\newblock Hugging Face dataset, 2026{\natexlab{a}}.
\newblock URL
  \url{https://huggingface.co/datasets/openadmet/pxr-challenge-train-test/tree/2b6c073af4498dae001c8e77adb42c7443371e3a}.
\newblock Revision 2b6c073af4498dae001c8e77adb42c7443371e3a;
  \url{https://doi.org/10.57967/hf/9731}; accessed 26 August 2026.

\bibitem[{OpenADMET Consortium}(2026{\natexlab{b}})]{openadmet2026leaderboard}
{OpenADMET Consortium}.
\newblock {OpenADMET PXR Blind Challenge: Final Activity Leaderboard}.
\newblock Hugging Face Space, 2026{\natexlab{b}}.
\newblock URL \url{https://huggingface.co/spaces/openadmet/pxr-challenge}.
\newblock Accessed 26 August 2026.

\bibitem[Parks et~al.(2020)Parks, Gaieb, Chiu, Yang, Shao, Walters, Jansen,
  McGaughey, Lewis, Bembenek, Ameriks, Mirzadegan, Burley, Amaro, and
  Gilson]{parks2020d3r}
Conor~D. Parks, Zied Gaieb, Michael Chiu, Huanwang Yang, Chenghua Shao,
  W.~Patrick Walters, Johanna~M. Jansen, Georgia McGaughey, Richard~A. Lewis,
  Scott~D. Bembenek, Michael~K. Ameriks, Tara Mirzadegan, Stephen~K. Burley,
  Rommie~E. Amaro, and Michael~K. Gilson.
\newblock {D3R} grand challenge 4: Blind prediction of protein--ligand poses,
  affinity rankings, and relative binding free energies.
\newblock \emph{Journal of Computer-Aided Molecular Design}, 34\penalty0
  (2):\penalty0 99--119, 2020.
\newblock \doi{10.1007/s10822-020-00289-y}.
\newblock URL \url{https://doi.org/10.1007/s10822-020-00289-y}.

\bibitem[Ramanjulu et~al.(2021)Ramanjulu, Williams, Lakdawala, DeMartino, Lan,
  and Marquis]{ramanjulu2021pxr}
Joshi~M. Ramanjulu, Shawn~P. Williams, Ami~S. Lakdawala, Michael~P. DeMartino,
  Yunfeng Lan, and Robert~W. Marquis.
\newblock Overcoming the pregnane {X} receptor liability: Rational design to
  eliminate {PXR}-mediated {CYP} induction.
\newblock \emph{ACS Medicinal Chemistry Letters}, 12\penalty0 (9):\penalty0
  1396--1404, 2021.
\newblock \doi{10.1021/acsmedchemlett.1c00187}.
\newblock URL \url{https://doi.org/10.1021/acsmedchemlett.1c00187}.

\bibitem[Rogers and Hahn(2010)]{rogers2010ecfp}
David Rogers and Mathew Hahn.
\newblock Extended-connectivity fingerprints.
\newblock \emph{Journal of Chemical Information and Modeling}, 50\penalty0
  (5):\penalty0 742--754, 2010.
\newblock \doi{10.1021/ci100050t}.
\newblock URL \url{https://doi.org/10.1021/ci100050t}.

\bibitem[Seidl et~al.(2023)Seidl, Vall, Hochreiter, and
  Klambauer]{seidl2023clamp}
Philipp Seidl, Andreu Vall, Sepp Hochreiter, and G{\"u}nter Klambauer.
\newblock Enhancing activity prediction models in drug discovery with the
  ability to understand human language.
\newblock In \emph{Proceedings of the 40th International Conference on Machine
  Learning}, volume 202 of \emph{Proceedings of Machine Learning Research},
  pages 30458--30490. PMLR, 2023.
\newblock URL \url{https://proceedings.mlr.press/v202/seidl23a.html}.

\bibitem[Stumpfe et~al.(2019)Stumpfe, Hu, and
  Bajorath]{stumpfe2019activitycliffs}
Dagmar Stumpfe, Huabin Hu, and J{\"u}rgen Bajorath.
\newblock Evolving concept of activity cliffs.
\newblock \emph{ACS Omega}, 4\penalty0 (11):\penalty0 14360--14368, 2019.
\newblock \doi{10.1021/acsomega.9b02221}.
\newblock URL \url{https://doi.org/10.1021/acsomega.9b02221}.

\bibitem[Swain et~al.(2026{\natexlab{a}})Swain, Castellanos, and
  MacDermott-Opeskin]{openadmet2026results}
Jon Swain, Maria Castellanos, and Hugo MacDermott-Opeskin.
\newblock {It's the End of the PXR Challenge as We Know It (and I feel fine)}.
\newblock OpenADMET blog post, 2026{\natexlab{a}}.
\newblock URL
  \url{https://openadmet.ghost.io/its-the-end-of-the-pxr-challenge-as-we-know-it-and-i-feel-fine/}.
\newblock Archived on Zenodo at \url{https://doi.org/10.5281/zenodo.21786098};
  accessed 26 August 2026.

\bibitem[Swain et~al.(2026{\natexlab{b}})Swain, Castellanos,
  MacDermott-Opeskin, and Walters]{openadmet2026halfway}
Jon Swain, Maria Castellanos, Hugo MacDermott-Opeskin, and Pat Walters.
\newblock {Woah, we're halfway there\ldots}.
\newblock OpenADMET blog post, 2026{\natexlab{b}}.
\newblock URL \url{https://openadmet.ghost.io/woah-were-halfway-there/}.
\newblock Archived on Zenodo at \url{https://doi.org/10.5281/zenodo.21785914};
  accessed 26 August 2026.

\bibitem[Swanson(2026)]{swanson2026admetaiv201}
Kyle Swanson.
\newblock {ADMET-AI} v2.0.1.
\newblock Python Package Index software release, 2026.
\newblock URL \url{https://pypi.org/project/admet-ai/2.0.1/}.
\newblock Version 2.0.1, released 22 February 2026; accessed 30 August 2026.

\bibitem[Swanson et~al.(2024)Swanson, Walther, Leitz, Mukherjee, Wu,
  Shivnaraine, and Zou]{swanson2024admetai}
Kyle Swanson, Parker Walther, Jeremy Leitz, Souhrid Mukherjee, Joseph~C. Wu,
  Rabindra~V. Shivnaraine, and James Zou.
\newblock {ADMET-AI}: A machine learning {ADMET} platform for evaluation of
  large-scale chemical libraries.
\newblock \emph{Bioinformatics}, 40\penalty0 (7):\penalty0 btae416, 2024.
\newblock \doi{10.1093/bioinformatics/btae416}.
\newblock URL \url{https://doi.org/10.1093/bioinformatics/btae416}.

\bibitem[Tschalzev et~al.(2026)Tschalzev, Erickson, Wang, Rangwala, L{\"u}dtke,
  Stuckenschmidt, and Bartelt]{tschalzev2026tabprep}
Andrej Tschalzev, Nick Erickson, Yuyang Wang, Huzefa Rangwala, Stefan
  L{\"u}dtke, Heiner Stuckenschmidt, and Christian Bartelt.
\newblock {TabPrep}: Closing the feature engineering gap in tabular benchmarks.
\newblock \emph{arXiv preprint arXiv:2606.02384}, 2026.
\newblock \doi{10.48550/arXiv.2606.02384}.
\newblock URL \url{https://arxiv.org/abs/2606.02384}.

\bibitem[Wu et~al.(2018)Wu, Ramsundar, Feinberg, Gomes, Geniesse, Pappu,
  Leswing, and Pande]{wu2018moleculenet}
Zhenqin Wu, Bharath Ramsundar, Evan~N. Feinberg, Joseph Gomes, Caleb Geniesse,
  Aneesh~S. Pappu, Karl Leswing, and Vijay Pande.
\newblock {MoleculeNet}: A benchmark for molecular machine learning.
\newblock \emph{Chemical Science}, 9\penalty0 (2):\penalty0 513--530, 2018.
\newblock \doi{10.1039/C7SC02664A}.
\newblock URL \url{https://doi.org/10.1039/C7SC02664A}.

\bibitem[Xia et~al.(2026)Xia, Gomes, Selman, and Szeider]{xia2026neurosymbolic}
Hai Xia, Carla~P. Gomes, Bart Selman, and Stefan Szeider.
\newblock Agentic neurosymbolic collaboration for mathematical discovery: A
  case study in combinatorial design.
\newblock \emph{arXiv preprint arXiv:2603.08322}, 2026.
\newblock \doi{10.48550/arXiv.2603.08322}.
\newblock URL \url{https://arxiv.org/abs/2603.08322}.

\bibitem[Zalte et~al.(2025)Zalte, Pang, Doner, and Green]{zalte_rigr_2025}
Akshat~Shirish Zalte, Hao-Wei Pang, Anna~C. Doner, and William~H. Green.
\newblock {RIGR}: Resonance-invariant graph representation for molecular
  property prediction.
\newblock \emph{Journal of Chemical Information and Modeling}, 65\penalty0
  (20):\penalty0 10832--10843, 2025.
\newblock \doi{10.1021/acs.jcim.5c00495}.
\newblock URL \url{https://doi.org/10.1021/acs.jcim.5c00495}.

\end{thebibliography}
}

\clearpage
\appendix

\section*{Appendix}

\section{Extended Challenge Settings}
\label{app:extended-challenge-settings}

This section describes the data release chronology and the evaluation protocols needed to interpret our development campaign.

\subsection{Data and Staged Information}
\label{app:data-statistics}

The organizers released primary PXR reporter dose-response data together with auxiliary single-concentration measurements and a PXR-null counter assay.
After a quality-control revision, the primary training set contained 4,139 compounds~\citep{openadmet2026launch,openadmet2026dataset}.
The \(pEC_{50}\) labels supplied the supervised target, whereas the auxiliary assays were made available to the participants for transfer, curation, or correction strategies.
At the launch of Phase-2, the organizers released labels for Analog Set~1 (\(n=253\)) and additional training data focused on SAR exploration around high-throughput chemistry (HTC) hits.
Analog Set~2 (\(n=260\)) labels remained hidden through the final deadline~\citep{openadmet2026halfway} and were only analyzed post-competition.
Table~\ref{tab:pxr-auxiliary-data} summarizes the available data, their availability and how they were utilized in our approach.

\begin{table}[H]
  \caption{Primary and auxiliary assay resources available during the PXR
  activity challenge~\citep{openadmet2026dataset,openadmet2026halfway}.}
  \label{tab:pxr-auxiliary-data}
  \centering
  \footnotesize
  \setlength{\tabcolsep}{3pt}
  \begin{tabularx}{\textwidth}{@{}
    >{\raggedright\arraybackslash}p{0.18\textwidth}
    >{\raggedright\arraybackslash}p{0.17\textwidth}
    >{\raggedright\arraybackslash}p{0.29\textwidth}
    >{\raggedright\arraybackslash}X@{}}
    \toprule
    \textbf{Resource} & \textbf{Scale} & \textbf{Assay signal} & \textbf{Role in our campaign} \\
    \midrule
    \multicolumn{4}{@{}l}{\textit{Phase 1}} \\
    Primary dose response
      & 4,139 molecules
      & PXR reporter dose--response; fitted \(pEC_{50}\), \(E_{\max}\), and fit uncertainty
      & Main training set for \(pEC_{50}\) prediction. 
      We did not use \(E_{\max}\) nor assay uncertainty. \\
    \addlinespace[2pt]
    Single-concentration screen
      & 21,003 measurements for 10,870 compounds
      & Estimated reporter \(\log_2\) fold change at specified screening concentrations, with associated statistics
      & We trained a Chemprop/CheMeleon auxiliary model to predict \(\log_2\) fold change and \(\log_{10}\) screening concentration. 
      These meta-features were used in four of five final \(pEC_{50}\) models. \\
    \addlinespace[2pt]
    PXR-null counter assay
      & 2,859 molecules
      & PXR-null dose--response, including fitted potency and \(E_{\max}\) sparse labels
      & Auxiliary-prediction and data-curation strategies were tested but were not retained. \\
    \addlinespace[2pt]
    Analog Set 1 (AS1)
      & 253 molecules
      & PXR dose--response: \(pEC_{50}\), \(E_{\max}\), and fit uncertainty
      & We used AS1 as the held-out set for \textit{Phase 2}.
      Final member models were refit on \textit{Training+AS1}. \\
    \midrule
    \multicolumn{4}{@{}l}{\textit{Phase 2}} \\
    HTChem crudes
      & 456 molecules
      & Crude-sample PXR dose--response estimates, \(E_{\max}\), yield metadata, and yield-corrected potency
      & Used neither in development nor in the final submission. \\
    \addlinespace[2pt]
    HTChem semi-pures
      & 96 molecules
      & Semi-purified-sample PXR dose--response estimates, \(E_{\max}\), yield metadata, and yield-corrected potency
      & Used neither in development nor in the final submission. \\
    \addlinespace[2pt]
    Analog Set 2 (AS2)
      & 260 molecules
      & PXR dose--response: \(pEC_{50}\), \(E_{\max}\), and fit uncertainty
      & We fitted the final consensus weights on OOF predictions for the 435 Training molecules most similar to the visible AS2 structures. \\
    \bottomrule
  \end{tabularx}

  \vspace{2pt}
  \begin{minipage}{\textwidth}
    \footnotesize
    \emph{Note.} The numbers shown above are the final counts after the organizer's QC revision. 
    For molecules in the training set overlapping the single-concentration data, auxiliary
    predictions were generated out of fold, grouped by molecular structure.
  \end{minipage}
\end{table}

We reused single-concentration data and AS1 adaptively during development, but the usage of HTChem resources was not investigated.
We did not use any proprietary assay data.

\subsection{Evaluation Protocol}
\label{app:metrics}

MAE was the primary local objective because it directly measures absolute \(pEC_{50}\) error and determined the final challenge ranking, while Pearson \(r\) supplied a complementary diagnostic of linear agreement.
The public evaluation additionally reported RAE, \(R^2\), Spearman \(\rho\), and Kendall \(\tau\).
We used Pearson \(r\) and root mean squared error (RMSE) to inspect individual models, but most optimization and decision-making remained based on MAE.

We report the evaluation protocols used for model development (Table~\ref{tab:evaluation-regimes}).
\begin{table}[H]
  \caption{Evaluation regimes used during the development campaign.}
  \label{tab:evaluation-regimes}
  \centering
  \footnotesize
  \setlength{\tabcolsep}{4pt}
  \begin{tabularx}{\linewidth}{@{}>{\raggedright\arraybackslash}p{0.21\linewidth}>{\raggedright\arraybackslash}p{0.30\linewidth}>{\raggedright\arraybackslash}X@{}}
    \toprule
    Regime & Evidence available & Role in our campaign \\
    \midrule
    Training OOF\newline\((n=4{,}139)\) & Five-fold out-of-fold predictions on the primary training set & Initial model validation. 
    Became a guardrail after promoting \textit{AS1 proxy} as the main validation target. \\
    \addlinespace[2pt]
    Stress holdout\newline\((n=828)\) & 20\% subset of the training set, by greedy similarity to \textit{AS1+AS2} structures & First "target-aware" validation split. \\
    \addlinespace[2pt]
    AS1 proxy\newline\((n=253)\) & Direct MAE on released AS1 labels & Primary selection policy from the start of Phase-2; our main held-out validation split during the campaign. \\
    \addlinespace[2pt]
    AS2-similar OOF\newline\((n=435)\) & Training OOF predictions selected for similarity to AS2 structures & Used to fit the final consensus weights and select the stretch factor. \\
    \bottomrule
  \end{tabularx}
\end{table}

The organizers' published evaluator aligns predictions and corresponding labels, then computes metrics over 1,000 bootstrap resamples of size \(n\), drawn with replacement using random seed 0~\citep{openadmet2026evaluator}.
The public results displayed bootstrap means and standard deviations, while final entries were ordered by MAE.
The interim leaderboard used Holm--Bonferroni-adjusted comparisons~\citep{openadmet2026halfway}.
For the final activity tiers, the organizers applied the Benjamini--Hochberg procedure~\citep{benjamini1995controlling} to 4,950 pairwise comparisons with a target false discovery rate of 5\%~\citep{openadmet2026results}.

\section{Implementation Details}
\label{app:implementation-details}

This section reconstructs the final ensemble predictor and research environment from configurations, manifests, aligned predictions, metric reports, and the logged interaction trace.

\subsection{Final Model Specification}
\label{app:final-model-specification}

This subsection describes the consensus used for the final submission rather than every model or hypothesis examined during development.
The final ensemble combined two radial-basis-function support-vector regressors, two TabM networks, and one LightGBM regressor (Table~\ref{tab:final-components})~\citep{drucker1996support,gorishniy2025tabm,ke2017lightgbm}.

\paragraph{Ensemble Components.}
Each consensus member originated as what we defined as \emph{base models}, configured with a data partitioning policy, feature representations, model backbone, and validation protocol.
Table~\ref{tab:final-components} specifies the architecture, feature blocks, hyperparameters and consensus weights for each member.

All five components used CLAMP~\citep{seidl2023clamp} and MiniMol~\citep{klaser2024minimol} learned embeddings together with ADMET-AI v2.0.1 predictions~\citep{swanson2024admetai,swanson2026admetaiv201}.
Here, a meta-prediction is the output of an upstream predictive model used as an input feature by a downstream model; we abbreviate the two meta-predictions learned from challenge single-concentration measurements as \textit{SC}.
Four members used SC features, while Jazzy descriptors~\citep{ghiandoni2023jazzy}, custom TabPrep-inspired structural/scaffold descriptors~\citep{tschalzev2026tabprep}, and residual ECFP4-neighbor summaries~\citep{rogers2010ecfp} supplied additional variation.

More details on exploratory branches are described in Appendix~\ref{app:transfer-strategies}.
Among the non-retained hypotheses, no final member used PXR-null counter-assay features, resonance-handling features, or the auxiliary HTChem measurements.
We remind that the submitted consensus is a deadline-constrained competition solution rather than an exhaustive optimum over every hypothesis and released data source.

\begin{table}[H]
  \caption{Model components of the final ensemble.}
  \label{tab:final-components}
  \centering
  \footnotesize
  \setlength{\tabcolsep}{4pt}
  \renewcommand{\tabularxcolumn}[1]{m{#1}}
  \begin{tabularx}{\linewidth}{@{}>{\raggedright\arraybackslash}m{0.23\linewidth}>{\raggedright\arraybackslash}m{0.11\linewidth}>{\raggedright\arraybackslash}Xr@{}}
    \toprule
    Component & Backbone & Molecular and auxiliary inputs & Weight \\
    \midrule
    Full-descriptor SVR\newline
    {\scriptsize\itshape \(C=1.77,\ \epsilon=0.047\)\newline \(\gamma=\mathrm{scale}\)} &
    RBF-SVR &
    CLAMP (768) and MiniMol (512) embeddings; Jazzy (7); ADMET-AI features (52); DrugBank-derived percentiles (52) & 0.275 \\
    \addlinespace[2pt]
    Auxiliary-transfer SVR\newline
    {\scriptsize\itshape \(C=1.09,\ \epsilon=0.149\)\newline \(\gamma=\mathrm{scale}\)} &
    RBF-SVR &
    CLAMP (768) and MiniMol (512) embeddings; ADMET-AI features (52); CheMeleon SC~(2) & 0.025 \\
    \addlinespace[2pt]
    Auxiliary-transfer TabM\newline
    {\scriptsize\itshape 220 epochs, batch 128\newline lr \(5.75\times10^{-4}\), \(k=24\)} &
    TabM &
    CLAMP (768) and MiniMol (512) embeddings; ADMET-AI features (52); DrugBank-derived percentiles (52); CheMeleon SC~(2) & 0.250 \\
    \addlinespace[2pt]
    Residual-neighbor TabM\newline
    {\scriptsize\itshape 260 epochs, batch 256\newline lr \(1.02\times10^{-3}\), \(k=24\)} &
    TabM &
    CLAMP (768) and MiniMol (512) embeddings; ADMET-AI features (52); DrugBank-derived percentiles (52); TabPrep-inspired descriptors (72); CheMeleon SC~(2); ECFP4 residual-neighbor summaries (84) & 0.150 \\
    \addlinespace[2pt]
    Auxiliary-transfer tree model\newline
    {\scriptsize\itshape 3,000 trees, 63 leaves\newline lr \(0.0046\)} &
    LightGBM &
    CLAMP (768) and MiniMol (512) embeddings; ADMET-AI features (52); CheMeleon SC~(2) & 0.300 \\
    \bottomrule
  \end{tabularx}

\end{table}

\paragraph{Single-concentration auxiliary model.}
We trained a multitask Chemprop~\citep{graff2026chempropv2} model initialized with CheMeleon~\citep{burns2026chemeleon}, using
ECFP4 fingerprints and RDKit descriptors.
The model predicted the assay's \(\log_2\) fold change and the
\(\log_{10}\) screening concentration. For molecules
overlapping in both the training and the single-concentration sets, we generated predictions
out of fold using five splits grouped by canonical SMILES; a separate
fit supplied predictions for the remaining structures.
The researcher proposed the multitask auxiliary model and the log-concentration target, which the agent implemented and evaluated.

\paragraph{TabPrep-inspired descriptors.}
We engineered 72 structural and scaffold descriptors using RDKit,
including molecular properties, ratios, scaffold statistics, and bins
derived from the training distribution. These features did not directly
use activity labels and were supplied to the residual-neighbor TabM.
The researcher proposed this feature-engineering direction, and a delegated agent implemented the descriptor block.

\paragraph{Residual-neighbor features.}
We computed residuals as the difference between the experimental \(pEC_{50}\) and out-of-fold
predictions from an auxiliary TabM model. For each molecule, we summarized
its nearest ECFP4 neighbors at neighborhood sizes \textit{\{1, 3, 5, 8, 16, 24, 50\}}, excluding
anchors in the query's grouped descriptor fold for training molecules.
Neighbor similarities, residual statistics and corrections, and
auxiliary predictions formed 84 candidate features supplied to the
residual-neighbor TabM before feature selection. The researcher proposed
using a delta as a descriptor, and the agent developed the
residual-neighbor feature block.

\paragraph{Feature processing.}
Non-finite values are median-imputed and near-constant columns are removed.
Where a feature budget was specified, we retained the top-ranked columns under univariate \(F\)-regression.
We standardized inputs to SVR and TabM, while LightGBM used the retained features on their native scale.

\paragraph{Consensus fitting.}
The human limited the consensus to five members and at most two members from one model family to encourage prediction diversity.
Within those constraints, the agent searched and assembled candidate pools and fitted nonnegative weights subject to upper bounds for each member.
The final consensus weights minimized MAE on out-of-fold predictions for the 435 original-training compounds most similar to the 260 visible AS2 structures:
\begin{equation}
  \label{eq:consensus-weight-fitting}
  \underset{\mathbf w}{\operatorname{minimize}}
  \sum_i\left|y_i-\sum_m w_m p_{im}\right|
  \quad\text{subject to}\quad
  w_m\geq0,\qquad \sum_mw_m=1,\qquad w_m\leq c_m.
\end{equation}
Consensus weights were also capped to prevent components from dominating the consensus.
In the row order of Table~\ref{tab:final-components}, the member-specific upper bounds \(c_m\) were \(1.00\), \(1.00\), \(0.25\), \(0.15\), and \(0.30\).

\paragraph{Calibration.}
A general behavior among all models was to underpredict high \(pEC_{50}\) values and overpredict low \(pEC_{50}\) values, which motivated a mean-preserving stretch of the consensus predictions.
A grid search on the same 435-row OOF slice led to a stretch factor of \(1.075\), empirically selected by the agent rather than theoretically derived.
The transformation \(\widetilde{p}_i=\bar p+1.075(p_i-\bar p)\) expands deviations around the all-513 prediction mean by 7.5\% while preserving that mean by construction.

\paragraph{Final refit.}
After choosing the consensus policy, we appended the AS1 to the main training set and refit each source model on the resulting 4,392 labeled rows.
We froze the member definitions, feature blocks, hyperparameters, caps, consensus weights and stretch.
The resulting consensus was finally used for submission on the 260 AS2 compounds.
Note that at this point, the consensus was applied without output clipping or further calibration.

Appendix~\ref{app:development-exchanges} presents excerpts on reformulating the single-concentration target and delegating TabPrep-inspired feature engineering, while Appendix~\ref{app:example-research-pivots} documents the selection of training compounds most similar to AS2, the calibration of the consensus predictions, and the human’s approval of the final refit.

\raggedbottom
\subsection{Ensemble Component and Stretch Analyses}
\label{app:ensemble-stretch-analyses}

We perform post-hoc analyses of the individual contribution of the components, as well as the impact of calibration on the final predictions.

\subsubsection{Member Predictions and Complementarity}
\label{app:member-complementarity}
\begin{figure}[H]
  \centering
  \includegraphics[width=\linewidth]{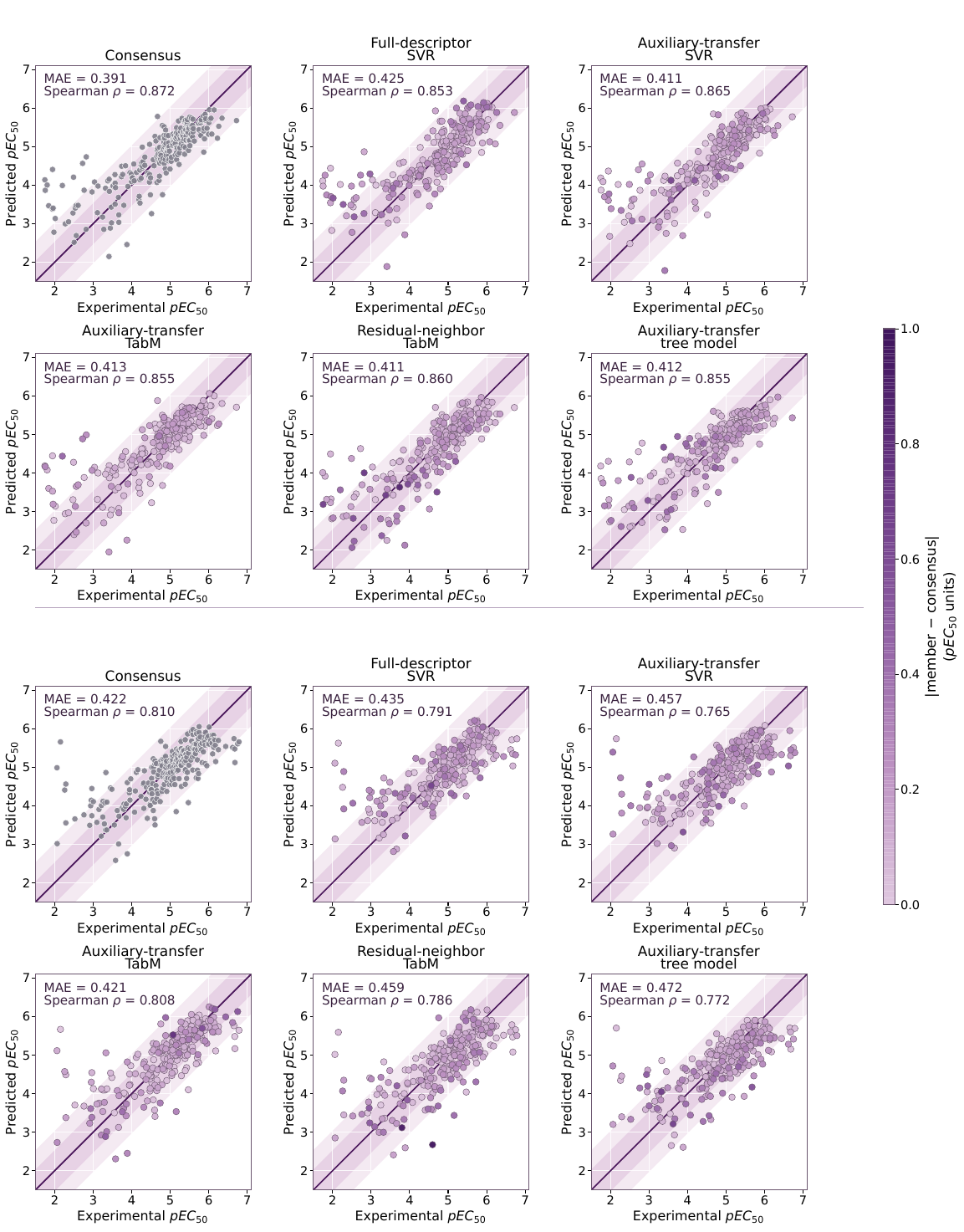}
  \caption{\textbf{Consensus and member predictions on AS1 and AS2.} Predicted versus experimental \(pEC_{50}\) values for the consensus and the five ensemble members on AS1 (\textbf{Top}, \(n=253\)) and AS2 (\textbf{Bottom}, \(n=260\)). The models were trained on the primary training set for AS1 and refit on Training+AS1 for AS2. Color indicates the absolute difference between member and consensus predictions. Margins indicate absolute errors within \(\pm 0.5\) and \(\pm 1.0\) log units.}
  \label{fig:as2-consensus-member-parity}
\end{figure}

Figure~\ref{fig:as2-consensus-member-parity} compares consensus and individual member predictions with experimental values on AS1, using models trained on the primary training set, and on AS2, using models refit on Training+AS1.
Figures~\ref{fig:as1-member-comparison} and \ref{fig:as2-member-comparison} show the corresponding spread of member predictions and their deviations from the consensus on each evaluation set.

The members make different predictions on the same compounds, although their signed prediction errors remain correlated (pairwise Pearson \(r=0.866\text{--}0.950\) on AS1 and \(r=0.890\text{--}0.948\) on AS2).
On both sets, the auxiliary-transfer TabM was closer to the consensus on average than the other two highest-weighted members, the full-descriptor SVR and the auxiliary-transfer tree model.
Although the consensus reduces MAE compared with each individual member
on AS1, the auxiliary-transfer TabM achieves a slightly lower MAE than
the consensus on AS2.
On both sets, the average range of member predictions was larger for compounds with experimental \(pEC_{50}<4\) than for those with \(4\leq pEC_{50}<6\).
The parity plots (Fig.~\ref{fig:as2-consensus-member-parity}) also show that the consensus and its members still made large errors for some compounds at the extremes of the activity range.

\clearpage
\flushbottom

\begin{landscape}
\begin{figure}[H]
  \centering
  \includegraphics[width=\linewidth,height=.84\textheight,keepaspectratio]{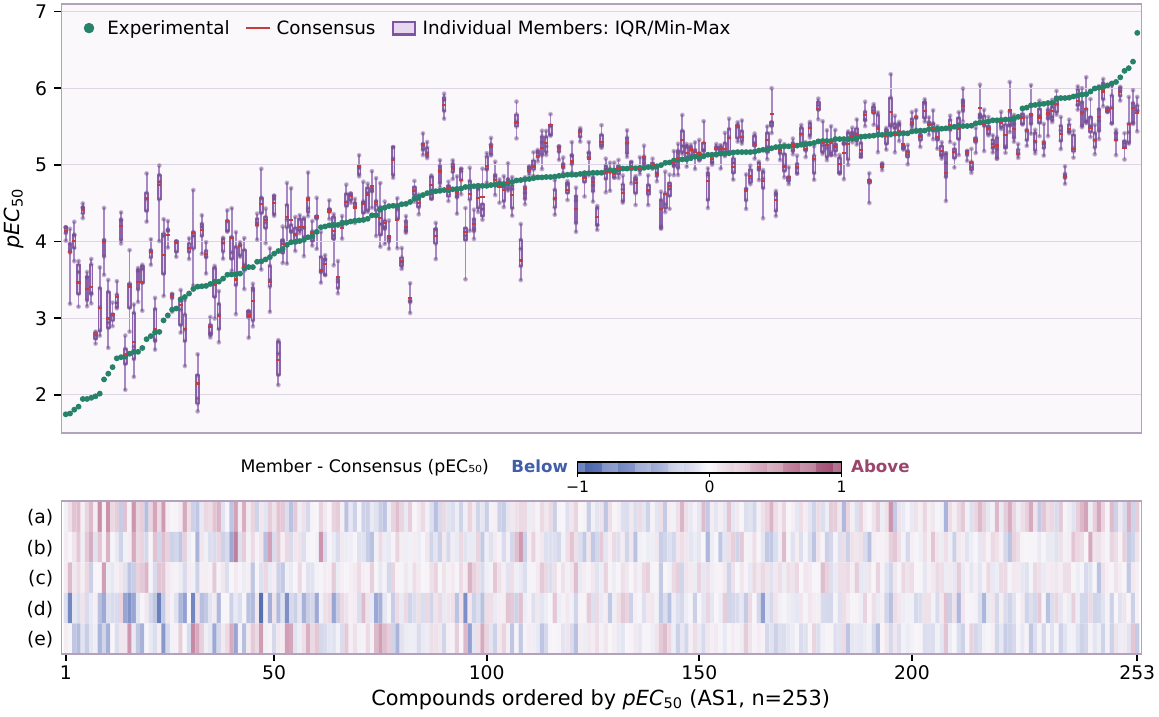}
  \caption{\textbf{Member predictions on AS1.} \textbf{Top:} Experimental \(pEC_{50}\) values and consensus and member predictions from models trained on the primary training set.
  Member-wise stretching uses the same factor as the consensus and is a post-hoc decomposition.
  The visualization is inspired by~\citet{openadmet2026retrospective}. 
  \textbf{Bottom:} Member minus consensus predictions for (a) Full-descriptor SVR, (b) Auxiliary-transfer SVR, (c) Auxiliary-transfer TabM, (d) Residual-neighbor TabM, and (e) Auxiliary-transfer tree model.}
  \label{fig:as1-member-comparison}
\end{figure}\newpage

\begin{figure}[H]
  \centering
  \includegraphics[width=\linewidth,height=.84\textheight,keepaspectratio]{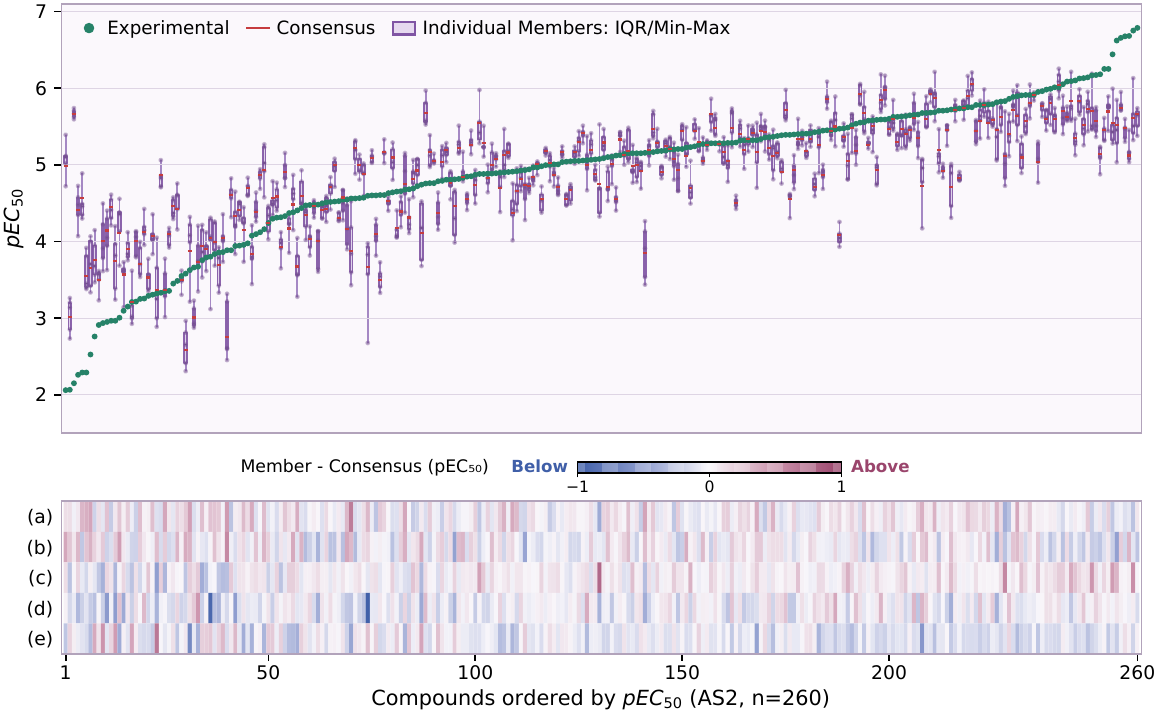}
  \caption{\textbf{Member predictions on AS2.} \textbf{Top:} Experimental \(pEC_{50}\) values and consensus and member predictions from models refit on Training+AS1. 
  Member-wise stretching uses the same factor as the consensus and is a post-hoc decomposition.
  The visualization is inspired by~\citet{openadmet2026retrospective}.
  \textbf{Bottom:} Member minus consensus predictions for (a) Full-descriptor SVR, (b) Auxiliary-transfer SVR, (c) Auxiliary-transfer TabM, (d) Residual-neighbor TabM, and (e) Auxiliary-transfer tree model.}
  \label{fig:as2-member-comparison}
\end{figure}

\end{landscape}

\subsubsection{Impact of Calibration via Prediction Stretching}
\label{app:prediction-stretching}
Figures~\ref{fig:as1-stretch-comparison} and \ref{fig:as2-stretch-comparison} visualize the impact of the mean-preserving stretch on the consensus predictions for AS1 and AS2, respectively.
Both settings use the same stretch factor of \(1.075\), selected by grid search on the 435-row out-of-fold subset most similar to AS2 (Appendix~\ref{app:final-model-specification}).
A first observation is that stretching reduces MAE on both AS1 (from 0.3975 to 0.3906) and AS2 (from 0.4288 to 0.4219), partially counteracting the tendency to underpredict high and overpredict low \(pEC_{50}\) values.
For some low-activity compounds that were difficult to predict across Tier~1 submissions~\citep{openadmet2026retrospective}, the consensus already substantially overpredicted \(pEC_{50}\), and stretching pushed those predictions farther above the experimental values.
These results suggest that stretching can improve consensus accuracy on average across AS1 and AS2 while worsening individual predictions that were already poor.

\begin{landscape}
\begin{figure}[H]
  \centering
  \includegraphics[width=.8306\linewidth,height=.95\textheight,keepaspectratio]{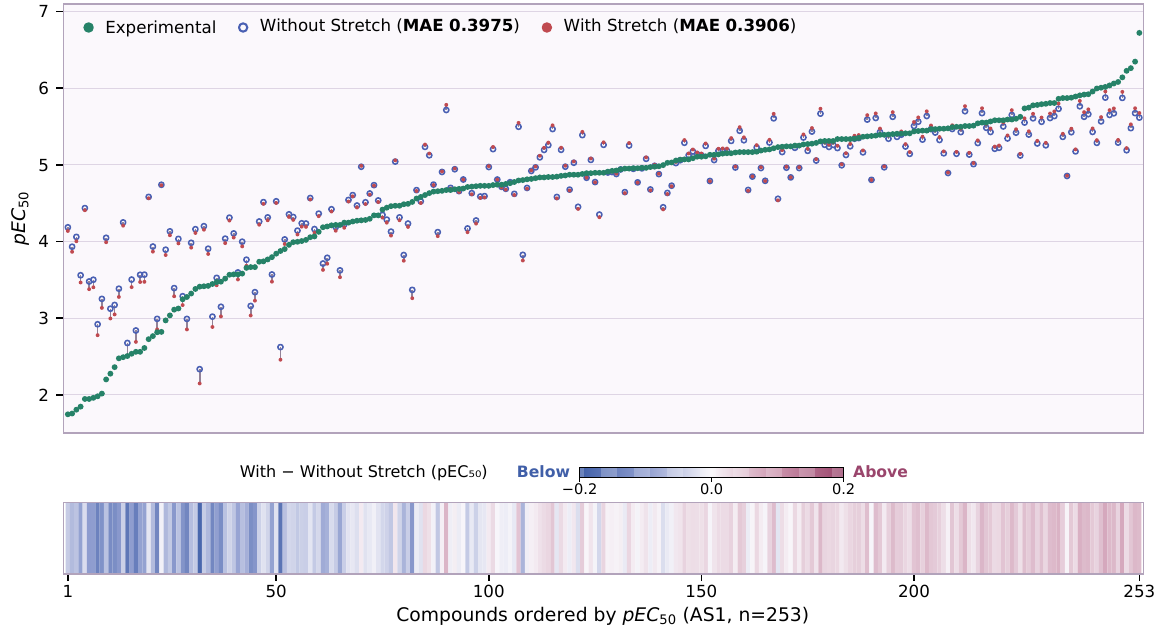}
  \caption{\textbf{Prediction stretching on AS1.} \textbf{Top:} Experimental \(pEC_{50}\) values and consensus predictions without and with stretching for models trained on the primary training set.
  The visualization is inspired by~\citet{openadmet2026retrospective}.
  \textbf{Bottom:} Stretched minus unstretched consensus predictions.}
  \label{fig:as1-stretch-comparison}
\end{figure}\newpage

\begin{figure}[H]
  \centering
  \includegraphics[width=.8306\linewidth,height=.95\textheight,keepaspectratio]{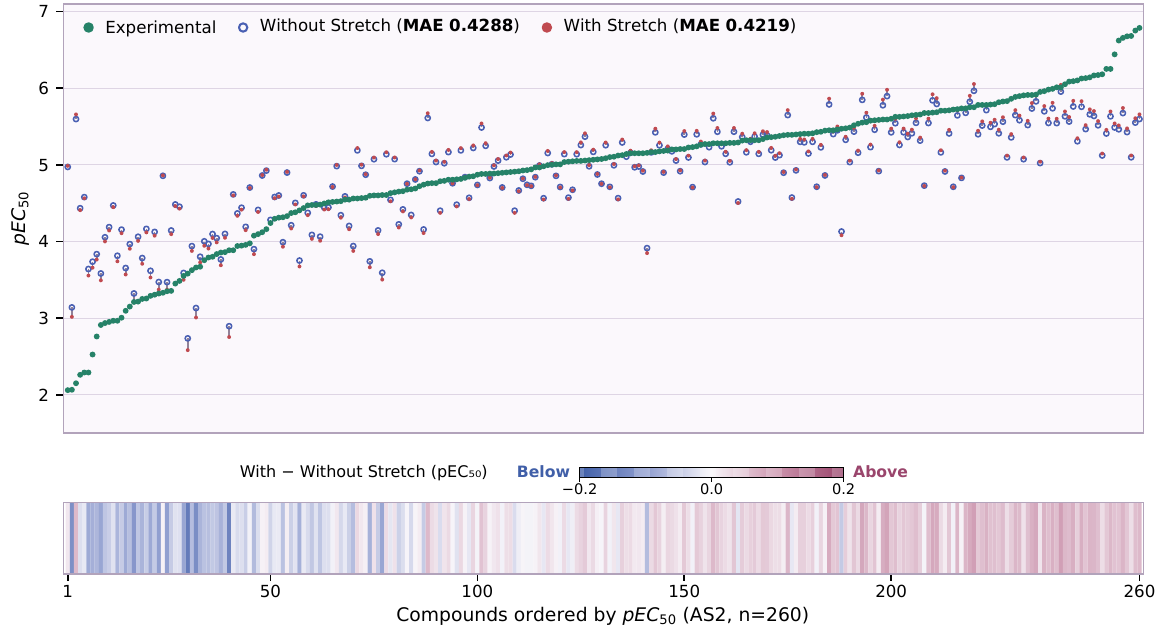}
  \caption{\textbf{Prediction stretching on AS2.} \textbf{Top:} Experimental \(pEC_{50}\) values and consensus predictions without and with stretching for models refit on Training+AS1.
  The visualization is inspired by~\citet{openadmet2026retrospective}.
  \textbf{Bottom:} Stretched minus unstretched consensus predictions.}
  \label{fig:as2-stretch-comparison}
\end{figure}

\end{landscape}

\subsection{Compute and Agentic Environment}
\label{app:hardware}
\label{app:agentic-environment}

\paragraph{Compute platform.}
We ran the campaign on an HPC cluster with an NVIDIA L40S partition.
The available Lenovo ThinkSystem SR675 V3 nodes had an AMD EPYC 9334 CPU (2.7 GHz), 371 GB of memory, and three 7.6 TB NVMe drives.

\paragraph{CPU and GPU execution.}
For final model training, the two TabM components were trained on a single NVIDIA L40S, while the SVR and LightGBM components were trained on CPU.

\subsubsection{General-Purpose Coding Agent}
\label{app:general-purpose-coding-agent}

\paragraph{Coding agent.}
We used Codex CLI 0.141.0.
At the time of the campaign, GPT-5.5 was used for the root context, while delegated tasks used variable reasoning settings.
The coding agent could inspect and edit the workspace, run scientific programs, submit and monitor Slurm jobs, and delegate bounded analyses to subagents.
Objectives, risk assessments, main research pivots, stopping decisions, and the final decision remained under human authority, as detailed in Appendix~\ref{app:role-taxonomy}.

\paragraph{Session trace.}
We provide counts of our Codex session to illustrate the orchestration activity.
The final Codex session contained 158 turn identifiers, 126 user-message events distributed across 59 turns, 75 compaction records covering 69 context windows, and 228 turn-context records.
The session records 107 subagent spawns and also contains 12,831 tool calls and 5,750 journal records.
Our challenge participation spanned approximately 12 calendar days.

\paragraph{Conversation continuity.}
The logged session trace captures one continuing interaction trajectory rather than a collection of independent sessions.
However, the agent was tasked with journaling its progress in evolving hypothesis files, selected Markdown checkpoints to help recover experiment status after context compaction or session interruption.
Configurations, manifests, aligned predictions, and metric files remained the authoritative experiment state.
We did not implement a principled persistent-memory system or evaluate the causal contribution of these records.

\subsubsection{Role Allocation}
\label{app:role-taxonomy}

We distinguish the work performed by each actor from the decisions it could authorize independently (Table~\ref{tab:role-taxonomy}).

\begin{table}[H]
  \caption{Observed actor responsibilities and authority during the campaign.}
  \label{tab:role-taxonomy}
  \centering
  \footnotesize
  \setlength{\tabcolsep}{4pt}
  \begin{tabularx}{\linewidth}{@{}>{\raggedright\arraybackslash}p{0.19\linewidth}>{\raggedright\arraybackslash}p{0.45\linewidth}>{\raggedright\arraybackslash}X@{}}
    \toprule
    Role & Primary function & Decision boundary \\
    \midrule
    Human Researcher &
    Supplied domain hypotheses, objectives, constraints, assessed risk. 
    Orchestrated the main agent thread.  &
    Authority over research direction, stopping, and submission.\\
    \addlinespace[2pt]
    Coding agent and bounded subagents &
    Implemented and debugged experiments, orchestrated jobs, inspected artifacts, summarized evidence, and suggegsted next actions. &
    Operated within human-set objectives and constraints, performed technical checks, recommended candidate models and actions.\\
    \addlinespace[2pt]
    AutoML and evaluation code &
    Explored configured spaces and computed metrics under declared regimes. &
    Could rank only within a supplied objective, candidate space, and budget.
    Remained programmatic. \\
    \addlinespace[2pt]
    \bottomrule
  \end{tabularx}
\end{table}

\clearpage
\section{Extended Results}
\label{app:extended-results}

We report the official leaderboard results, summarize approaches tested during development, present selected excerpts from human--agent interactions, and discuss limitations and reproducibility.

\subsection{Final Leaderboard}
\label{app:challenge-specific-analysis}

The activity track attracted over 350 unique participants, and the organizers evaluated 100 final entries on AS2~\citep{openadmet2026results}.
The top 28 entries formed Tier~1, an organizer-defined grouping based on sequential comparisons with the top-ranked entry rather than a claim of pairwise equivalence~\citep{openadmet2026retrospective}.
Our submission ranked 13th; Table~\ref{tab:final-activity-leaderboard} reports the five public regression metrics for all Tier~1 entries and a retrospective baseline.

\begin{table}[H]
  \caption{AS2 performance of all 28 Tier~1 entries~\citep{openadmet2026leaderboard}. 
  We report a retrospective naïve RF+ECFP4 baseline predictions averaged across three seeds. 
  Values are bootstrap means \(\pm\) standard deviations. 
  Rank was determined by MAE.
  Bold indicates the best mean in each column. 
  Gray marks entries flagged as using proprietary data in the leaderboard.}
  \label{tab:final-activity-leaderboard}
  \centering
  \footnotesize
  \setlength{\tabcolsep}{3pt}
  \begin{tabular}{@{}rccccc@{}}
    \toprule
    \shortstack{Submission\\rank} & MAE \(\downarrow\) & RAE \(\downarrow\) & \(R^2\) \(\uparrow\) & Spearman \(\rho\) \(\uparrow\) & Kendall \(\tau\) \(\uparrow\) \\
    \midrule
    \rowcolor{black!7} 1 & \(\mathbf{0.4061 \pm 0.0280}\) & \(\mathbf{0.5631 \pm 0.0329}\) & \(0.5982 \pm 0.0640\) & \(\mathbf{0.8269 \pm 0.0280}\) & \(0.6430 \pm 0.0238\) \\
    2 & \(0.4092 \pm 0.0281\) & \(0.5676 \pm 0.0332\) & \(0.5907 \pm 0.0682\) & \(0.8245 \pm 0.0283\) & \(\mathbf{0.6438 \pm 0.0249}\) \\
    3 & \(0.4104 \pm 0.0282\) & \(0.5692 \pm 0.0331\) & \(0.5886 \pm 0.0678\) & \(0.8216 \pm 0.0284\) & \(0.6409 \pm 0.0253\) \\
    4 & \(0.4113 \pm 0.0277\) & \(0.5703 \pm 0.0319\) & \(0.6008 \pm 0.0571\) & \(0.8161 \pm 0.0257\) & \(0.6225 \pm 0.0241\) \\
    \rowcolor{black!7} 5 & \(0.4121 \pm 0.0292\) & \(0.5713 \pm 0.0294\) & \(0.5790 \pm 0.0628\) & \(0.8107 \pm 0.0290\) & \(0.6245 \pm 0.0258\) \\
    6 & \(0.4139 \pm 0.0267\) & \(0.5741 \pm 0.0324\) & \(\mathbf{0.6075 \pm 0.0602}\) & \(0.8201 \pm 0.0250\) & \(0.6280 \pm 0.0230\) \\
    7 & \(0.4149 \pm 0.0290\) & \(0.5751 \pm 0.0283\) & \(0.5701 \pm 0.0649\) & \(0.8095 \pm 0.0288\) & \(0.6225 \pm 0.0248\) \\
    8 & \(0.4152 \pm 0.0286\) & \(0.5755 \pm 0.0292\) & \(0.5802 \pm 0.0637\) & \(0.8172 \pm 0.0288\) & \(0.6310 \pm 0.0244\) \\
    \rowcolor{black!7} 9 & \(0.4170 \pm 0.0301\) & \(0.5780 \pm 0.0311\) & \(0.5600 \pm 0.0635\) & \(0.8092 \pm 0.0295\) & \(0.6333 \pm 0.0263\) \\
    \rowcolor{black!7} 10 & \(0.4192 \pm 0.0302\) & \(0.5811 \pm 0.0312\) & \(0.5573 \pm 0.0635\) & \(0.8080 \pm 0.0297\) & \(0.6335 \pm 0.0264\) \\
    \rowcolor{black!7} 11 & \(0.4205 \pm 0.0303\) & \(0.5829 \pm 0.0329\) & \(0.5506 \pm 0.0652\) & \(0.8093 \pm 0.0299\) & \(0.6338 \pm 0.0264\) \\
    12 & \(0.4213 \pm 0.0296\) & \(0.5841 \pm 0.0326\) & \(0.5528 \pm 0.0644\) & \(0.8028 \pm 0.0300\) & \(0.6221 \pm 0.0266\) \\
    \textbf{13 (ours)} & \(0.4221 \pm 0.0285\) & \(0.5852 \pm 0.0307\) & \(0.5743 \pm 0.0562\) & \(0.8067 \pm 0.0270\) & \(0.6184 \pm 0.0244\) \\
    14 & \(0.4222 \pm 0.0289\) & \(0.5852 \pm 0.0275\) & \(0.5681 \pm 0.0578\) & \(0.8141 \pm 0.0278\) & \(0.6261 \pm 0.0244\) \\
    15 & \(0.4228 \pm 0.0284\) & \(0.5860 \pm 0.0258\) & \(0.5751 \pm 0.0582\) & \(0.8222 \pm 0.0281\) & \(0.6368 \pm 0.0242\) \\
    16 & \(0.4231 \pm 0.0274\) & \(0.5869 \pm 0.0338\) & \(0.5894 \pm 0.0575\) & \(0.8154 \pm 0.0266\) & \(0.6288 \pm 0.0244\) \\
    17 & \(0.4247 \pm 0.0286\) & \(0.5888 \pm 0.0283\) & \(0.5667 \pm 0.0606\) & \(0.8126 \pm 0.0283\) & \(0.6234 \pm 0.0240\) \\
    18 & \(0.4255 \pm 0.0278\) & \(0.5902 \pm 0.0340\) & \(0.5826 \pm 0.0626\) & \(0.8167 \pm 0.0264\) & \(0.6256 \pm 0.0242\) \\
    19 & \(0.4271 \pm 0.0286\) & \(0.5921 \pm 0.0290\) & \(0.5650 \pm 0.0577\) & \(0.8209 \pm 0.0270\) & \(0.6321 \pm 0.0238\) \\
    20 & \(0.4275 \pm 0.0288\) & \(0.5929 \pm 0.0326\) & \(0.5608 \pm 0.0609\) & \(0.8035 \pm 0.0286\) & \(0.6188 \pm 0.0249\) \\
    21 & \(0.4283 \pm 0.0285\) & \(0.5939 \pm 0.0317\) & \(0.5726 \pm 0.0565\) & \(0.8079 \pm 0.0273\) & \(0.6176 \pm 0.0245\) \\
    22 & \(0.4287 \pm 0.0293\) & \(0.5941 \pm 0.0256\) & \(0.5502 \pm 0.0536\) & \(0.8179 \pm 0.0260\) & \(0.6288 \pm 0.0236\) \\
    23 & \(0.4289 \pm 0.0295\) & \(0.5947 \pm 0.0333\) & \(0.5538 \pm 0.0618\) & \(0.7951 \pm 0.0265\) & \(0.6029 \pm 0.0249\) \\
    24 & \(0.4291 \pm 0.0295\) & \(0.5947 \pm 0.0260\) & \(0.5516 \pm 0.0602\) & \(0.8197 \pm 0.0265\) & \(0.6351 \pm 0.0243\) \\
    25 & \(0.4317 \pm 0.0303\) & \(0.5986 \pm 0.0333\) & \(0.5363 \pm 0.0638\) & \(0.7617 \pm 0.0344\) & \(0.5790 \pm 0.0283\) \\
    26 & \(0.4322 \pm 0.0295\) & \(0.5993 \pm 0.0324\) & \(0.5412 \pm 0.0614\) & \(0.8081 \pm 0.0319\) & \(0.6332 \pm 0.0276\) \\
    27 & \(0.4357 \pm 0.0287\) & \(0.6039 \pm 0.0264\) & \(0.5582 \pm 0.0550\) & \(0.8099 \pm 0.0257\) & \(0.6149 \pm 0.0228\) \\
    28 & \(0.4360 \pm 0.0287\) & \(0.6043 \pm 0.0264\) & \(0.5576 \pm 0.0550\) & \(0.8107 \pm 0.0257\) & \(0.6156 \pm 0.0228\) \\
    \midrule
    \shortstack[r]{RF+ECFP4\\(Baseline)} & \(0.6477 \pm 0.0353\) & \(0.8983 \pm 0.0363\) & \(0.1751 \pm 0.0564\) & \(0.4443 \pm 0.0516\) & \(0.3083 \pm 0.0378\) \\
    \bottomrule
  \end{tabular}
\end{table}

\raggedbottom
\subsection{Approaches Tested During Development}
\label{app:transfer-strategies}
\label{app:rigr-analysis}
\label{app:abandoned-hypotheses}

We describe selected approaches explored during development. Appendix~\ref{app:final-model-specification} details the final recipe.

\paragraph{Pretrained molecular representations.}
Figure~\ref{fig:research-trajectory} shows that the human decided early to experiment with CLAMP~\citep{seidl2023clamp} and MiniMol~\citep{klaser2024minimol} embeddings as well as ADMET-AI property features~\citep{swanson2024admetai,swanson2026admetaiv201} as inputs to the primary \(pEC_{50}\) models.
These decisions were based on previous literature reports of predictive performance on potency and ADME properties~\citep{fischer2025deep}.
This led to noticeable improvements in MAE on AS1.

\paragraph{Auxiliary-assay transfer.}
We trained a separate model on single-concentration measurements to predict a compound's screening concentration and its fold change.
These two values (denoted as meta-predictions) were then used as features for the primary models.
This two-stage multi-fidelity approach follows the inductive predicted-label feature augmentation studied by \citet{buterez_multifidelity_2024}.
The same approach was attempted on the PXR-null counter assay.

\paragraph{Training data augmentation and curation.}
We tested adding curated ChEMBL PXR activity measurements within training folds. For counter-assay curation, we matched compounds by canonical SMILES and used fitted potency in both assays and counter-assay \(E_{\max}\) to flag training rows for exclusion or downweighting.
In a separate experiment, we grouped curated ChEMBL and PubChem measurements by source and endpoint. We used model predictions and activity summaries from fingerprint neighbors within these groups as features for the primary regressor.

\paragraph{Structural descriptors and resonance handling.}
We tested TabPrep-inspired structural and scaffold descriptors and ECFP4 residual-neighbor features as inputs to TabM (Appendix~\ref{app:final-model-specification}).
Inspired by \citet{zalte_rigr_2025}, we also tested a resonance-handling strategy that enumerated resonance forms with RMG-Py and took the median prediction across forms for each molecule and auxiliary target.
\par

Table~\ref{tab:tested-approaches} summarizes the hypothesis families evaluated during development and the observations retained from completed implementations.

\begingroup
\setlength{\intextsep}{6pt plus 2pt minus 1pt}

\begin{table}[H]
  \caption{Modeling approaches tested during the campaign.}
  \label{tab:tested-approaches}
  \centering
  \footnotesize
  \setlength{\tabcolsep}{4pt}
  \begin{tabularx}{\linewidth}{@{}>{\raggedright\arraybackslash}p{0.31\linewidth}>{\raggedright\arraybackslash}X@{}}
    \toprule
    Hypothesis & Campaign observation \\
    \midrule
    Feature augmentation - Public pretrained features &
    We evaluated fixed CLAMP and MiniMol embeddings and ADMET-AI property predictions across SVR, TabM, and LightGBM \textit{base models}. These models generally achieved lower AS1 MAE during development, but the individual contribution of each feature block remains unresolved. \\
    \addlinespace[2pt]
    Feature augmentation - SC meta-predictions &
    Auxiliary models predicted log concentration and fold change from single-concentration measurements; grouped OOF predictions were used as features for primary \(pEC_{50}\) regression. \\
    \addlinespace[2pt]
    Feature augmentation - PXR-null counter assay &
    Auxiliary models trained on PXR-null measurements supplied predictions as features to the primary \(pEC_{50}\) regressors; completed variants did not improve the promotion metrics. \\
    \addlinespace[2pt]
    Data augmentation - External ChEMBL PXR measurements &
    Models trained on the resulting augmented datasets did not improve the promotion metrics. \\
    \addlinespace[2pt]
    Data augmentation - Resonance Invariance &
    We tested RDKit proxies and median auxiliary predictions across resonance forms generated with RMG-Py. Neither approach meaningfully improved the promotion metrics. \\
    \addlinespace[2pt]
    Tail and distribution-shift corrections &
    We tested bounded residual and activity-cliff corrections and used unlabeled target structures to reweight training data. We set the corrections aside and stopped reweighting after it fell short on internal validation. \\
    \bottomrule
  \end{tabularx}
\end{table}

\endgroup

These results describe how selected implementations performed under the campaign’s evaluation conditions. Which approaches work best across a broader range of implementations and settings remains an open question.
The final consensus retained public pretrained representations in all five members and SC meta-predictions in four.
We omitted the tested approaches that used counter-assay data, external ChEMBL measurements, resonance handling, tail corrections, or distribution-shift reweighting from the submitted recipe.

\subsection{Selected Interaction Logs}
\label{app:selected-interaction-logs}

The following subsections cover example decisions that changed the campaign trajectory, exchanges that shaped individual experiments, and errors corrected before submission.
We lightly edited some dialogue for readability, condensed some sequences of events, and summarized selected tool results.
Bracketed ellipses mark omissions, and italicized text in brackets marks editorial substitutions.

\Needspace{.42\textheight}
\subsubsection{Example Research Pivots}
\label{app:example-research-pivots}

Table~\ref{tab:research-pivots} summarizes the four pivotal interactions discussed in Section~\ref{sec:results}.
Whether the agent would have independently proposed revising the evaluation and selection criteria remains open (Appendix~\ref{app:functional-counterfactual}).
The excerpts following the table trace the discussions and actions behind each decision.

\begin{table}[H]
  \caption{Human and agent contributions to pivotal research decisions.}
  \label{tab:research-pivots}
  \centering
  \footnotesize
  \setlength{\tabcolsep}{3pt}
  \begin{tabularx}{\linewidth}{@{}>{\raggedright\arraybackslash}p{0.14\linewidth}>{\raggedright\arraybackslash}p{0.22\linewidth}>{\raggedright\arraybackslash}X>{\raggedright\arraybackslash}p{0.23\linewidth}@{}}
    \toprule
    Pivot & Human intent & Agent contribution & Decision or outcome \\
    \midrule
    Evaluation objective &
    Use the released AS1 labels to guide Phase 2 model selection. &
    Computed MAE on all 253 AS1 compounds and kept the OOF and stress-holdout checks. &
    AS1 became the primary development set. \\
    \addlinespace[2pt]
    Prediction complementarity &
    Limit the ensemble to five models and look for complementary predictions. &
    Averaged two SVRs. The pair reached \(0.419\) AS1 MAE, compared with \(0.426\) and \(0.428\) individually. &
    Kept both through submission. The human later capped each backbone at two members. \\
    \addlinespace[2pt]
    Overfitting risk \& generalization &
    Prioritize generalization to AS2 over small gains on AS1. &
    Compared how many predictions each correction changed. The smaller correction changed fewer predictions and had an AS1 MAE only \(0.00012\) higher. &
    The agent recommended the smaller correction provisionally. The final submission omitted it. \\
    \addlinespace[2pt]
    Target-aware final fitting &
    Use AS2 structures to identify training compounds relevant to the blind test. &
    Fitted weights and selected the stretch using OOF predictions for the 435 training compounds most similar to AS2. &
    The human approved the refit on all 4,392 Training+AS1 rows with the settings fixed. \\
    \bottomrule
  \end{tabularx}
\end{table}

\addvspace{24pt}
\begin{transcriptentry}
\begin{episode}{Evaluation Objective}
\TranscriptQuote{Human}{The main metric to optimise should be the MAE on the phase1 test set, in preparation to the final phase 2 set}
\TranscriptQuote{Agent}{\omitted{} The clean Phase-2 stress/OOF metrics are still useful as guardrails against overfitting, but I’ll treat phase-1 test MAE as the primary optimization metric going forward because that is the closest labelled proxy for the final Phase-2 test set. \omitted}
\TranscriptQuote{Human}{\Editorial{Can you confirm} that evaluation should be done on the 253 held-out molecules?}
\TranscriptQuote{Agent}{\omitted{} I’ve already started changing the code to make \texttt{phase1\_selection\_best.json} the primary leaderboard for this campaign, separate from \texttt{internal\_best.json}.}
\TranscriptEvidence{Among the early \(pEC_{50}\) models, the SVR using CLAMP and MiniMol embeddings ranked ahead of the Chemprop model initialized with CheMeleon on AS1 (MAE \(0.4721\) vs.\ \(0.5582\)), reversing their order on the internal stress holdout (\(0.4885\) vs.\ \(0.4625\)).}
\end{episode}
\TranscriptSummary{The human changed the primary selection metric to MAE on the released AS1 outcomes. The agent adopted the new criterion and retained the training-set OOF and stress-holdout metrics as complementary checks. See Appendix~\ref{app:metrics} for the evaluation protocol.}
\end{transcriptentry}

\newpage
\vspace*{\fill}
\begingroup
\setlength{\transcriptbubblegap}{4pt}
\begin{transcriptentry}
\begin{episode}{Prediction Complementarity}
\TranscriptQuote{Human}{\omitted{} consensus models should be built over no more than 5 models (to hope that the robustness will generalize), \omitted}
\TranscriptQuote{Agent}{The diversity scan found the useful signal: one max-feature-limited model (\Editorial{384-feature SVR}, archived) is less correlated with the all-feature plateau and pairs very well with \Editorial{the all-feature SVR}. \omitted}
\TranscriptQuote{Agent}{The materialized consensus confirmed the scan: the equal two-model diverse pair is now the leader at \texttt{0.41870} phase-1 MAE, with internal holdout \texttt{0.45958} and OOF \texttt{0.47701}. The train-only optimized weights were slightly worse on phase-1, so the simple equal blend is the current best.}
\TranscriptQuote{Agent}{I’m going to add a small, explicit consensus option for weight caps. The motivation is concrete: unconstrained OOF weights give TabM almost half the blend and improve internal metrics while worsening phase-1; a capped run lets us test whether TabM adds diversity without letting it dominate.}
\TranscriptQuote{Human}{As you underlined, the TabM architecture now dominates the consensus. \omitted{} The top-5 consensus models cannot have more than two times the same main model (e.g. TabM). \omitted}
\TranscriptQuote{Agent}{I’m adding consensus architecture accounting now: each component will carry a \texttt{main\_model\_family}, and top-5 builds will reject recipes with more than two components from the same family. \omitted}
\end{episode}
\TranscriptSummary{The human capped the ensemble at five models. The agent identified two complementary \textit{base models} whose averaged predictions reached an AS1 MAE of 0.419, compared with 0.426 for the all-feature SVR and 0.428 for the 384-feature SVR. The human later capped each backbone at two members for the final ensemble in response to TabM dominance. See Appendix~\ref{app:member-complementarity} for the final ensemble members’ predictions.}
\end{transcriptentry}

\addvspace{12pt}
\begin{transcriptentry}
\begin{episode}{Overfitting Risk \& Generalization}
\TranscriptQuote{Human}{I think the goal should be to find the heuristics that minimize the risk of overfitting Phase1 and maximize the possibility to generalize to Phase2.}
\TranscriptQuote{Agent}{Agreed. I’m shifting the selection rule from “lowest phase1 MAE by any tiny increment” to a robustness screen: train-only evidence first, small bounded corrections, similar touch rates on unblinded vs still-blinded rows, and no preference for ultra-fine threshold gains unless the gain is material.}
\TranscriptQuote{Agent}{For that reason, I would treat \Editorial{the 4.22-threshold variant} as the current metric lead, but not automatically as the safest final choice over \Editorial{the 4.20-threshold variant}: it gains only \texttt{0.00012} MAE, uses a larger cap setting, and touches 3 additional test rows. \omitted}
\TranscriptQuote{Agent}{\omitted{} the recommended risk-adjusted choice is \Editorial{the 4.20-threshold variant}: almost identical MAE, smaller cap, fewer changed rows, and no extra threshold micro-gain dependency.}
\end{episode}
\TranscriptSummary{As the deadline approached, the human prioritised robustness over marginal improvements on AS1. The agent recommended the more conservative low-activity correction, which changed fewer predictions and increased AS1 MAE by only 0.00012. See Appendix~\ref{app:transfer-strategies} for the outcome of the low-activity correction branch.}
\end{transcriptentry}

\vfill
\newpage
\vspace*{\fill}
\begin{transcriptentry}
\begin{episode}{Target-Aware Final Fitting}
\TranscriptQuote{Human}{\omitted{} Instead of evaluating on an internal OOF most similar to the Phase 1 molecules, make the OOF most similar to the Phase 2 (still blinded) molecules. \omitted}
\TranscriptQuote{Agent}{The main consensus script already supports OOF rows most similar to “test”, but that means all 513 test rows. The new sprint needs the similarity target to be only the 260 still-blinded rows, so I’m implementing that as an isolated last-minute generator.}
\TranscriptQuote{Agent}{\omitted{} compute each OOF row’s max ECFP4 similarity to the remaining 260 still-blinded molecules, and optimize consensus weights only on the highest-similarity slice. \omitted}
\TranscriptQuote{Agent}{\omitted{} The lower-MAE phase1-tuned stretch exists at \texttt{0.390237}, but I would not file it: the stretch factor was chosen directly on all 253 phase1 labels, so the overfit risk is higher.}
\TranscriptQuote{Agent}{\omitted{} I’m doing a fine local sweep around the current winner: OOF fraction near \texttt{0.10} and stretch step \texttt{0.005}, keeping the same leakage profile.}
\TranscriptEvidence{The selected 10.5\% slice comprised 435 of 4,139 OOF rows. Its minimum nearest-AS2 Tanimoto similarity was 0.324.}
\TranscriptQuote{Agent}{The fine sweep improved the risk-adjusted candidate: fraction \texttt{0.105}, stretch \texttt{1.075}, phase1 MAE \texttt{0.390647}. This is still selected by still-blinded-like OOF internally; the remaining overfit risk is that we are choosing among nearby fractions after seeing phase1 audit.}
\TranscriptQuote{Human}{\Editorial{If this submission fits our validation well}, lock all settings. Now the goal is to rebuild the EXACT same consensus model with all exact same settings, but by including the phase1 molecules in the training set. \omitted}
\TranscriptQuote{Agent}{\omitted{} No more tuning in this goal. It is a frozen-recipe final retrain with Phase1 added.}
\TranscriptQuote{Agent}{The lock recipe and final inputs are written. Counts are correct: 4139 original training rows, 253 Phase1 rows added, 4392 final training rows, 513 compatibility test rows, and 260 still-blinded rows.}
\TranscriptQuote{Agent}{Locked final retrain is complete. \omitted{} Same 5 components, descriptors, hyperparameters, caps, weights, and stretch \texttt{1.075}. \omitted}
\TranscriptQuote{Human}{Please double-check carefully if all training settings are exactly exactly the same (base architectures, hyperparameters, features and meta predictions, consensus weights...)}
\TranscriptEvidence{The settings audit reported that all five source components matched. The maximum absolute change in a consensus weight was 0.}
\end{episode}
\TranscriptSummary{The human prompted the agent to narrow the similarity target to AS2. The agent ranked training rows by their maximum ECFP4 Tanimoto similarity to AS2, fitted the weights on the 435 highest-ranked OOF rows, and selected the stretch factor on the same rows. The human authorized a final refit on \textit{Training+AS1} and then asked the agent to check that the same model configurations, feature inputs, and consensus settings were used. See Appendix~\ref{app:final-model-specification} for the consensus fitting and final refit.}
\end{transcriptentry}
\endgroup
\vfill
\newpage

\Needspace{.45\textheight}
\noindent\begin{minipage}{\linewidth}
\subsubsection{Development Exchanges}
\label{app:development-exchanges}

These exchanges show how the human reformulated the screening-concentration target after the agent noted that the raw predictions barely varied, and how the human and agent co-developed the TabPrep-inspired descriptors.
They also show how the agent tested training-data reweighting in response to the human’s proposal for test-time adaptation and ended the experiment after it fell short on internal validation.
\end{minipage}\par

\begin{transcriptentry}
\begin{episode}{Multi-Fidelity Auxiliary Prediction}
\TranscriptQuote{Human}{\omitted{} for meta-predictions of single-dose concentration assays, we should also try to train a ChemProp CheMeleon multi-task model to predict \Editorial{screening concentration} and \Editorial{\(\log_2\) fold change} using the native CheMeleon features + ECFP4 + RDKit. The predicted values of the train set (2 values) can then be used as extra features. \omitted}
\TranscriptEvidence{The middle half of the raw concentration predictions in the feature table fell between \(21\) and \(24\,\mu\mathrm{M}\). Grouped out-of-fold \(R^2\) was near zero for screening concentration and about \(0.39\) for log fold change.}
\TranscriptQuote{Human}{Maybe the \Editorial{screening concentration} endpoint should be transformed to the log scale}
\TranscriptQuote{Agent}{Yes. The current raw \Editorial{screening concentration} target is on a tiny absolute scale and the OOF result was basically near-constant, so a log transform is the more defensible auxiliary target. \omitted}
\TranscriptEvidence{After retraining, grouped out-of-fold \(R^2\) remained near zero for log concentration and about \(0.39\) for log fold change. A retrospective check found that the middle half of the saved predictions fell between \(16.2\) and \(17.6\,\mu\mathrm{M}\) when converted back from the log scale.}
\TranscriptQuote{Agent}{The log10 cache is valid: 4,652 canonical rows, no missing train/test rows, two finite nonzero features, 2,735 main-train rows replaced by grouped OOF predictions, \omitted}
\end{episode}
\TranscriptSummary{The human proposed the CheMeleon auxiliary task and suggested predicting screening concentration on a log scale after the raw predictions showed little variation. The agent retrained the auxiliary model and verified the regenerated features. These features were used in four of the five final ensemble members. See Appendix~\ref{app:final-model-specification} for the single-concentration auxiliary model.}
\end{transcriptentry}

\addvspace{12pt}
\begin{transcriptentry}
\begin{episode}{TabPrep-Inspired Feature Engineering}
\TranscriptQuote{Human}{I think it's still interesting to investigate feature-engineering \Editorial{inspired by TabPrep} \omitted}
\TranscriptQuote{Main Agent}{\omitted{} I can therefore test \Editorial{the proposed descriptors} first as feature blocks with \Editorial{existing tabular models} \omitted}
\TranscriptQuote{Human}{\omitted{} You may run parallel subagents to go few steps further and then coordinate what would transpose best. \omitted}
\TranscriptQuote{Subagent Report}{\omitted{} Adds 72 target-free columns: RDKit ratios, lipophilicity/polarity proxies, Murcko scaffold train-count/reference deltas, and train-distribution quantile bins. \omitted}
\TranscriptEvidence{The TabM with the new descriptors reached an AS1 MAE of \(0.41234\), close to \(0.41186\) for the leading TabM.}
\TranscriptQuote{Human}{\Editorial{Try} to run HPO for this track.}
\TranscriptQuote{Main Agent}{Agreed; I’ve just added a dedicated TabM Optuna wrapper for the TabPrep structural track. \omitted}
\TranscriptQuote{Main Agent}{One useful new signal did appear: the TabPrep structural TabM HPO produced a \(0.41129\) phase-1 MAE candidate, slightly better than the previous best individual at \(0.41186\). \omitted}
\TranscriptEvidence{A later sweep on the same track reached an AS1 MAE of \(0.40794\) for the standalone TabM.}
\end{episode}
\TranscriptSummary{While the agent was tuning tabular models, the human proposed exploring TabPrep-inspired feature engineering. The agent suggested testing the descriptors in existing tabular models and delegated their construction. The human then requested HPO, which lowered the TabM’s AS1 MAE. The final ensemble’s residual-neighbor TabM used the same descriptor block. See Appendix~\ref{app:final-model-specification} for the TabPrep-inspired descriptors.}
\end{transcriptentry}

\begin{transcriptentry}
\begin{episode}{Stopping a Reweighting Experiment}
\TranscriptQuote{Human}{\omitted{} And I'd like to add a new hypothesis to improve our top models: Test-Time Adaptation. \omitted}
\TranscriptEvidence{A classifier distinguishing training compounds from the 513 challenge compounds achieved a cross-validated ROC AUC of \(0.924\) with the base features and \(0.999\) with the feature set that included nearest-neighbor summaries.}
\TranscriptQuote{Agent}{\Editorial{A classifier could distinguish training compounds from target compounds using the existing model inputs. With nearest-neighbor features, the two groups were almost perfectly distinguishable.} That supports a \Editorial{training-data reweighting experiment}, with caution around overcorrecting the most target-like rows.}
\TranscriptQuote{Agent}{\omitted{} generate clipped train-only weights if feasible, and run one internal-gated probe. No phase-1 audit unless it clears the same kind of internal gate.}
\TranscriptEvidence{The LightGBM run used training weights clipped to \([0.5, 2.0]\). Its MAE was \(0.4533\) on the stress holdout and \(0.4742\) out of fold.}
\TranscriptQuote{Agent}{The TTA-1 LightGBM run completed. \Editorial{The internal results were too weak,} so I’m not auditing or promoting it. \omitted}
\end{episode}
\TranscriptSummary{The human suggested adding test-time adaptation to the existing pipelines. The agent examined how readily training and target compounds could be distinguished and pursued a bounded reweighting experiment. The LightGBM run fell short on internal validation, so the agent stopped and disqualified the experiment instead of promoting it. See Appendix~\ref{app:transfer-strategies} for the other approaches tested during development.}
\end{transcriptentry}

\Needspace{.33\textheight}
\subsubsection{Example Failure Corrections}
\label{app:example-failure-modes}

Table~\ref{tab:failure-status} reports cases in which the research loop initially admitted an invalid procedure or an overgeneralized interpretation and corrected it before the final submission.
The excerpts below show how the agent spotted a suspicious audit result and corrected the error without any human intervention, and how the human observed an ambiguous result and asked the agent for more detailed analysis before making the next decision.
These examples illustrate how both the human and agent could monitor the campaign but do not guarantee that every consequential error was detected.
We discuss completed but negative modeling hypotheses separately in Appendix~\ref{app:transfer-strategies}.

\begingroup
\setlength{\intextsep}{4pt plus 1pt minus 1pt}

\begin{table}[H]
  \caption{Examples of errors detected and corrected during the campaign.}
  \label{tab:failure-status}
  \centering
  \footnotesize
  \setlength{\tabcolsep}{4pt}
  \begin{tabularx}{\linewidth}{@{}>{\raggedright\arraybackslash}p{0.18\linewidth}>{\raggedright\arraybackslash}p{0.38\linewidth}>{\raggedright\arraybackslash}X@{}}
    \toprule
    Issue & Detection & Correction and scope \\
    \midrule
    Invalid zero-MAE result &
    The agent traced the value to a report-only diagnostic mistakenly selected as a candidate. &
    It restricted artifact eligibility and rebuilt the ranking, excluding the invalid result. \\
    \addlinespace[2pt]
    Outcome--prediction mix-up &
    The agent found that an OOF diagnostic used the observed outcome instead of the prediction. &
    The evaluator was corrected and the affected checks were rerun before the final submission. \\
    \addlinespace[2pt]
    Ambiguous correction coverage &
    The researcher asked how prediction changes from a calibration experiment were split between AS1 and AS2. &
    The agent reported separate counts for AS1 (54 of 253, 21.3\%) and still-blinded AS2 (38 of 260, 14.6\%). \\
    \bottomrule
  \end{tabularx}
\end{table}

\endgroup

\begingroup
\setlength{\transcriptbubblegap}{1pt}
\begin{transcriptentry}
\begin{episode}{Invalid Zero-MAE Result}
\begin{dialoguebubble}[colback=dialogueBackground]
  \textbf{Context}\enspace The agent tested whether selectively lowering some consensus predictions would improve accuracy on AS1.
\end{dialoguebubble}\par\vspace{\transcriptbubblegap}
\TranscriptQuote{Agent}{The first audit came back as MAE \texttt{0.0}, which is a red flag: the audit runner inferred the true \texttt{pEC50} column from a diagnostic CSV instead of the adjusted prediction. \omitted}
\TranscriptQuote{Agent}{The fixed activity-cliff attenuation is negative on \Editorial{the incumbent}: phase1 MAE worsens from \texttt{0.395642} to \texttt{0.398337}, with 18/253 phase1 rows adjusted. \omitted}
\TranscriptQuote{Agent}{\omitted{} the audit updater surfaced a stale invalid 0.0 activity-cliff audit as “best” \omitted}
\TranscriptQuote{Agent}{\omitted{} I’m tightening that to require a real frozen artifact directory with a manifest and submission before it can be selectable.}
\TranscriptEvidence{The rebuilt ranking restored the incumbent at an AS1 MAE of 0.395642.}
\end{episode}
\TranscriptSummary{The audit reported zero MAE because it read experimental \(pEC_{50}\) values as predictions. The agent flagged the anomaly and reran the audit with the adjusted predictions, finding a higher AS1 MAE. From then on, the agent only ranked hypotheses with a valid audit.}
\end{transcriptentry}

\begin{transcriptentry}
\begin{episode}{Ambiguous Correction Coverage}
\begin{dialoguebubble}[colback=dialogueBackground]
  \textbf{Context}\enspace An adjustment in the consensus calibration changed 92 of 513 test predictions, without specifying how the individual AS1/AS2 partitions were affected.
\end{dialoguebubble}\par\vspace{\transcriptbubblegap}
\TranscriptQuote{Human}{How many of these 92/513 are not among the 253 unblinded molecules? To assess the risk of overfitting the unblinded molecules.}
\TranscriptQuote{Agent}{I’m calculating this directly from the current-best \texttt{submission\_diagnostics.csv} by intersecting rows with nonzero \texttt{low\_activity\_correction} against \texttt{data/activity\_test\_phase1\_unblinded.csv}.}
\TranscriptEvidence{The correction changed 54 of 253 AS1 predictions and 38 of 260 still-blinded AS2 predictions.}
\TranscriptQuote{Agent}{\omitted{} That means the sidecar is not exclusively acting on unblinded rows, but it is denser on them: 21.3\% of phase1 rows versus 14.6\% of the remaining blinded rows.}
\end{episode}
\TranscriptSummary{The human asked for separate counts to assess the risk of overfitting to AS1. The agent found that the correction changed a larger share of AS1 predictions and later used the similarity of adjustment rates across AS1 and AS2 as one criterion for shortlisting candidate submissions.}
\end{transcriptentry}
\endgroup

\Needspace{.24\textheight}
\subsection{Limitations and Reproducibility}
\label{app:functional-counterfactual}

\paragraph{Causal scope.}
The blind-challenge time and compute budget was dedicated to developing and optimizing predictions rather than to matched human-only, agent-only, HPO-free, or memory-free replays.
By the end of the challenge, an exact campaign reproduction could no longer restore the original information state as bias now exists in both human and agent behavior.
The role analysis therefore describes functions observed in the retained campaign but does not establish actor necessity, a causal collaboration gain, or quantified acceleration.

\paragraph{Evaluation scope.}
The final consensus weights and stretch were optimized using a similarity-selected subset of the training data, which may limit generalization to other target distributions.
Repeatedly selecting models using AS1 can favor decisions tailored to that released set (i.e., overfitting), while the single AS2 evaluation cannot isolate the contribution of a feature family, auxiliary data source, consensus rule, or interaction pivot.
Visible AS2 structures also informed the target-aware consensus procedure, making it transductive rather than target-agnostic.
Retrospective comparisons can reveal proxy-selection failures but cannot be treated as additional prospective evaluations.

\paragraph{Reproducibility scope.}
We retained configurations, manifests, aligned prediction arrays, metric reports, and the interaction trace, which support documentary reconstruction of the final policy and selected decisions.
An exact end-to-end replay remains unavailable because some runtime source snapshots, environment locks, and complete compute records were not preserved.
Also, the stochastic nature of API calls, the adaptive reuse of AS1 outcomes, and the transductive consensus procedure prevent a deterministic replay of the original session.
Accordingly, the archive supports an auditable reconstruction rather than a fully reproducible package.

\end{document}